\documentclass[3p,12pt,times,authoryear]{elsarticle}

\usepackage{amsmath}
\usepackage{float}
\usepackage{geometry}
\usepackage{lineno}
\usepackage{setspace}
\usepackage{booktabs}
\usepackage[colorlinks=true,linkcolor=blue,citecolor=blue,urlcolor=blue]{hyperref}
\journal{Journal of Rock Mechanics and Geotechnical Engineering}

\begin{document}
\doublespacing

\begin{frontmatter}

\title{Discovering internal states for multi-scale constitutive modelling of granular materials}

%% Author name
\author[a]{Yi Zhu}
\author[a]{Su Chen\corref{cor1}}
\author[a]{Xiaojun Li}
%% Author affiliation
\cortext[cor1]{E-mail address: chensuchina@126.com}
\affiliation[a]{organization={State Key Laboratory of Bridge Safety and Resilience, Beijing University of Technology},
            city={Beijing},
            postcode={100124}, 
            country={China}}

\begin{abstract}
\doublespacing
Constitutive modelling of soils remains a fundamental challenge in geomechanics, largely owing to the difficulty of linking evolving microstructures to macroscopic observations and identifying the underlying internal state and its evolution laws. To bridge this gap, we propose a new paradigm for data- and physics-driven cross-scale constitutive modelling, termed Granular Contact-Graph Latent Evolution (GraCoLE), integrating graph neural networks, symbolic regression and continuum thermodynamics. GraCoLE learns low-dimensional internal variables from particle contact graphs generated by discrete element simulations and jointly discovers their evolution laws and explicit free-energy functions. By separating constitutive discovery from material calibration, particle-scale structural information is embedded in constitutive equations that can subsequently be calibrated using macroscopic measurements alone. Application to Karlsruhe fine sand reveals that six internal variables suffice to represent the internal-state evolution in each of the investigated drained and undrained models, capturing recoverable and cumulative state changes while exhibiting distinct mechanical roles. The resulting models accurately predict stress responses under diverse loading conditions. Finite-element implementation further demonstrates their effectiveness in homogeneous and nonuniform boundary-value problems, reproducing measured specimen responses and yielding load–settlement behaviour and strain fields comparable to those of SANISAND. GraCoLE extends the role of artificial intelligence from learning macroscopic material responses to discovering their underlying constitutive laws, opening a new avenue for connecting particle-scale structural evolution with engineering-scale mechanical prediction.
\end{abstract}

\begin{keyword}
Granular materials \sep Cross-scale constitutive modelling \sep Internal variables \sep Graph neural networks \sep Symbolic regression
\end{keyword}

\end{frontmatter}
\doublespacing
\thispagestyle{plain}

\section{Introduction}
Constitutive modelling of soils is a central problem in geomechanics. A constitutive model describes how soil responds to loading and provides the material basis for predicting ground deformation, bearing capacity and stability in engineering analyses \citep{Potts2003}. At the material-point level, the predicted response to a loading increment depends on how the model represents the current macroscopic state and accounts for the effects of prior loading. In critical-state elastoplasticity, effective stress and specific volume describe the macroscopic state, and hardening variables such as preconsolidation pressure represent the effects of plastic compression \citep{RoscoeEtAl1958,MendozaMunizDeFarias2020}. Formulations for anisotropic and structured soils introduce additional variables to describe yield-surface rotation and the degradation of soil structure during loading \citep{WheelerEtAl2003,BelokasKavvadas2010}. These formulations encode the effects of loading history through different representations of the material state. A fundamental question is how such continuum descriptions relate to the evolving internal structure of soil and capture the information needed to predict its subsequent response.

Thermodynamic constitutive modelling provides a framework for relating the continuum response of soil to changes in its microstructure. In this framework, internal variables represent aspects of the material state that retain the effects of prior loading. The free energy defines the thermodynamic forces conjugate to these variables, and the requirement of non-negative dissipation constrains their evolution \citep{Collins1997,CollinsKelly2002}. At the continuum scale, internal variables provide a reduced description of internal structure and its evolution, with their selection guided by the mechanisms relevant to the problem. Plastic strain is a common choice in elastoplasticity \citep{CollinsKelly2002}, but its identification from measured deformation relies on an elastic--plastic decomposition that is difficult to establish unambiguously in granular materials \citep{PouraghaWan2018}. Its use as a state variable has also been questioned within granular solid hydrodynamics, where elastic strain is adopted and total and plastic strains are not regarded as uniquely defined state descriptors \citep{LudingEtAl2021}. Structural quantities such as contact fabric tensors are also introduced as internal variables to describe the directional organisation of particle contacts \citep{FuDafalias2015}. Since different fabric measures capture different aspects of the macroscopic response \citep{KuhnEtAl2015}, a central task is to identify a compact set of internal variables that captures the structural changes relevant to the response being modelled. Thermodynamic consistency and agreement with macroscopic stress--strain curves provide useful support for this choice, but offer limited insight into how the selected internal variables represent these structural changes.

The complexity and history dependence of soil deformation, together with the difficulty of expressing the underlying mechanisms in tractable constitutive equations, have encouraged the development of data-driven approaches. A range of artificial intelligence models have been used to learn path-dependent responses from loading histories, while physics-encoded models incorporate mechanical constraints into the learning process \citep{ZhangEtAl2020,Zhang2025jmps,WangEtAl2024,zhu2026neural,ZHU2026100740}. Symbolic regression has also been used to obtain explicit constitutive equations from macroscopic data \citep{CHEN2026114759,ZhuEtAl2025}. Conventional soil tests, however, mainly provide specimen-scale stress--strain histories and bulk state measurements. Tracking particle motions and resolving the evolution of three-dimensional contact networks and interparticle forces during loading remain experimentally demanding, requiring specialised measurements and reconstruction techniques \citep{ZhaoEtAl2021,HurleyEtAl2017}. Consequently, models developed from conventional laboratory datasets often have to learn history effects primarily from macroscopic records, with little accompanying information on structural evolution. Under these conditions, data-driven constitutive models are primarily informed by macroscopic observations, with limited direct evidence linking their learned representations to particle-scale structural evolution.

\begin{figure}[H]
    \centering
    \includegraphics[width=0.9\linewidth]{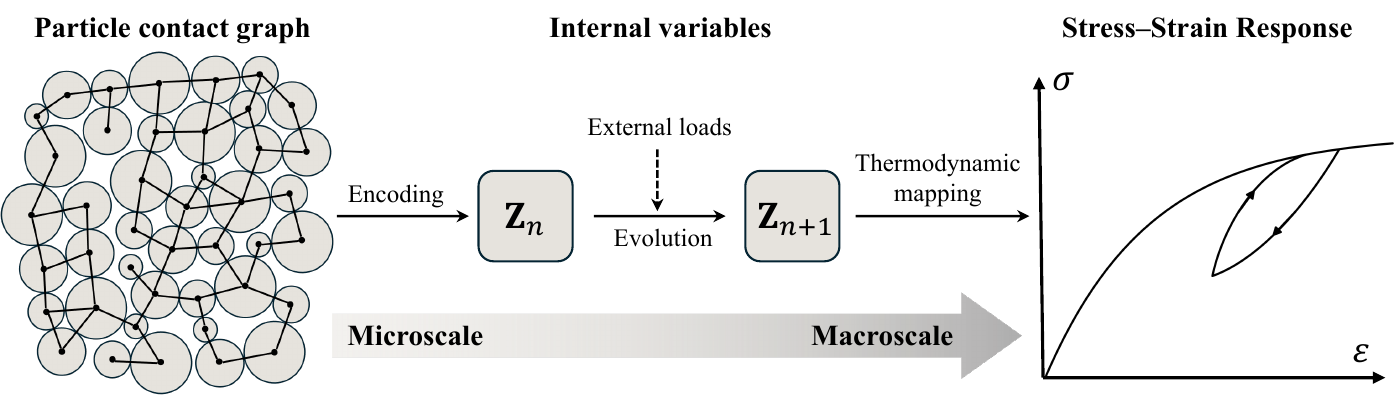}
    \caption{Conceptual illustration of cross-scale constitutive modelling.}
    \label{fig:concept}
\end{figure}

Given the difficulty of observing soil microstructure during loading, a central challenge in soil constitutive modelling is to identify internal variables and their evolution laws when experimental data are limited to macroscopic stress--strain histories. Figure~\ref{fig:concept} illustrates the conceptual link between particle contact graphs and the macroscopic stress--strain response through internal variables, their evolution laws and a thermodynamic formulation. Building on this concept, we propose the Granular Contact-Graph Latent Evolution (GraCoLE) framework to identify internal variables and constitutive relations from particle-scale simulations and to calibrate the resulting model against macroscopic experimental data. Contact-graph sequences constructed from discrete element method (DEM) simulations track the evolution of particle structure and interactions during loading. A graph encoder compresses these sequences onto a low-dimensional latent manifold whose coordinates serve as internal variables. Their strain-driven evolution laws and a free-energy function of strain and the internal state are learned jointly with the encoder, with stress components obtained by partial differentiation of the free energy with respect to strain. Macroscopic stress--strain histories are then used to learn the mapping from measurable initial conditions to the initial internal state and recalibrate the coefficients of the evolution and free-energy equations. To make the model interpretable and differentiable for engineering use, symbolic regression provides explicit expressions for the evolution laws and free energy, exposing how internal-state evolution shapes the stress response. Validation against Karlsruhe fine sand (KFS) tests across diverse loading conditions, complemented by finite-element boundary-value simulations with GraCoLE implemented as a user-defined material model, demonstrates the framework's effectiveness. GraCoLE thus opens a new route from particle-scale state discovery to explicit constitutive models calibrated against macroscopic tests and deployed in engineering analysis.

\section{Methodology}
\subsection{Thermodynamic formulation}
\label{sec:thermodynamic-formulation}

Consider isothermal, coaxial triaxial deformation of the soil skeleton, with compression taken as positive. The effective stress invariants and logarithmic strain measures are defined as
\begin{equation}
\begin{aligned}
p &= \frac{\sigma'_a+2\sigma'_r}{3},
& q &= \sigma'_a-\sigma'_r,\\
\varepsilon_v &= \varepsilon_a+2\varepsilon_r,
& \varepsilon_q &= \varepsilon_a-\frac{\varepsilon_v}{3},
\end{aligned}
\label{eq:triaxial-measures}
\end{equation}
where $a$ and $r$ denote the axial and radial directions. For coaxial deformation, the principal logarithmic strain rates give the principal stretching rates \citep{XiaoEtAl1997}. The mechanical power per unit reference volume is therefore
\begin{equation}
\mathcal{P}
=J\left(\sigma'_a\dot{\varepsilon}_a+2\sigma'_r\dot{\varepsilon}_r\right)
=J\left(p\dot{\varepsilon}_v+q\dot{\varepsilon}_q\right),
\quad J=\exp(-\varepsilon_v).
\label{eq:reference-stress-power}
\end{equation}

Let $\psi(\varepsilon_v,\varepsilon_q,\boldsymbol{\xi})$ denote the Helmholtz free energy per unit reference volume, where $\boldsymbol{\xi}$ is the vector of internal variables. The isothermal Clausius--Duhem inequality requires that the mechanical dissipation rate $\delta\Phi=\mathcal{P}-\dot{\psi}$ be non-negative \citep{Collins1997,CollinsKelly2002}. Applying the chain rule gives
\begin{equation}
\begin{aligned}
\delta\Phi
={}&\left(Jp-\frac{\partial\psi}{\partial\varepsilon_v}\right)\dot{\varepsilon}_v
+\left(Jq-\frac{\partial\psi}{\partial\varepsilon_q}\right)\dot{\varepsilon}_q
-\frac{\partial\psi}{\partial\boldsymbol{\xi}}
 \cdot\dot{\boldsymbol{\xi}}
\geq 0.
\end{aligned}
\label{eq:thermodynamic-dissipation}
\end{equation}

If mechanical dissipation arises entirely from the evolution of the internal variables, virtual strain variations at fixed $\boldsymbol{\xi}$ are nondissipative. Requiring Eq.~\eqref{eq:thermodynamic-dissipation} to vanish for arbitrary independent strain rates at fixed $\boldsymbol{\xi}$ gives
\begin{equation}
p=\frac{1}{J}\left.\frac{\partial\psi}{\partial\varepsilon_v}\right|_{\boldsymbol{\xi}},
\qquad
q=\frac{1}{J}\left.\frac{\partial\psi}{\partial\varepsilon_q}\right|_{\boldsymbol{\xi}}.
\label{eq:energy-derived-stress}
\end{equation}
Substitution into Eq.~\eqref{eq:thermodynamic-dissipation} gives the remaining condition on the evolution of the internal variables,
\begin{equation}
\delta\Phi
=-\frac{\partial\psi}{\partial\boldsymbol{\xi}}
 \cdot\dot{\boldsymbol{\xi}}
\geq 0.
\label{eq:internal-dissipation}
\end{equation}
The stress relations in Eq.~\eqref{eq:energy-derived-stress} and the dissipation condition in Eq.~\eqref{eq:internal-dissipation} form the thermodynamic basis for the constitutive model developed below.

\subsection{Overview of GraCoLE}
\label{sec:gracole-overview}

\begin{figure}[t]
    \centering
    \includegraphics[width=\linewidth]{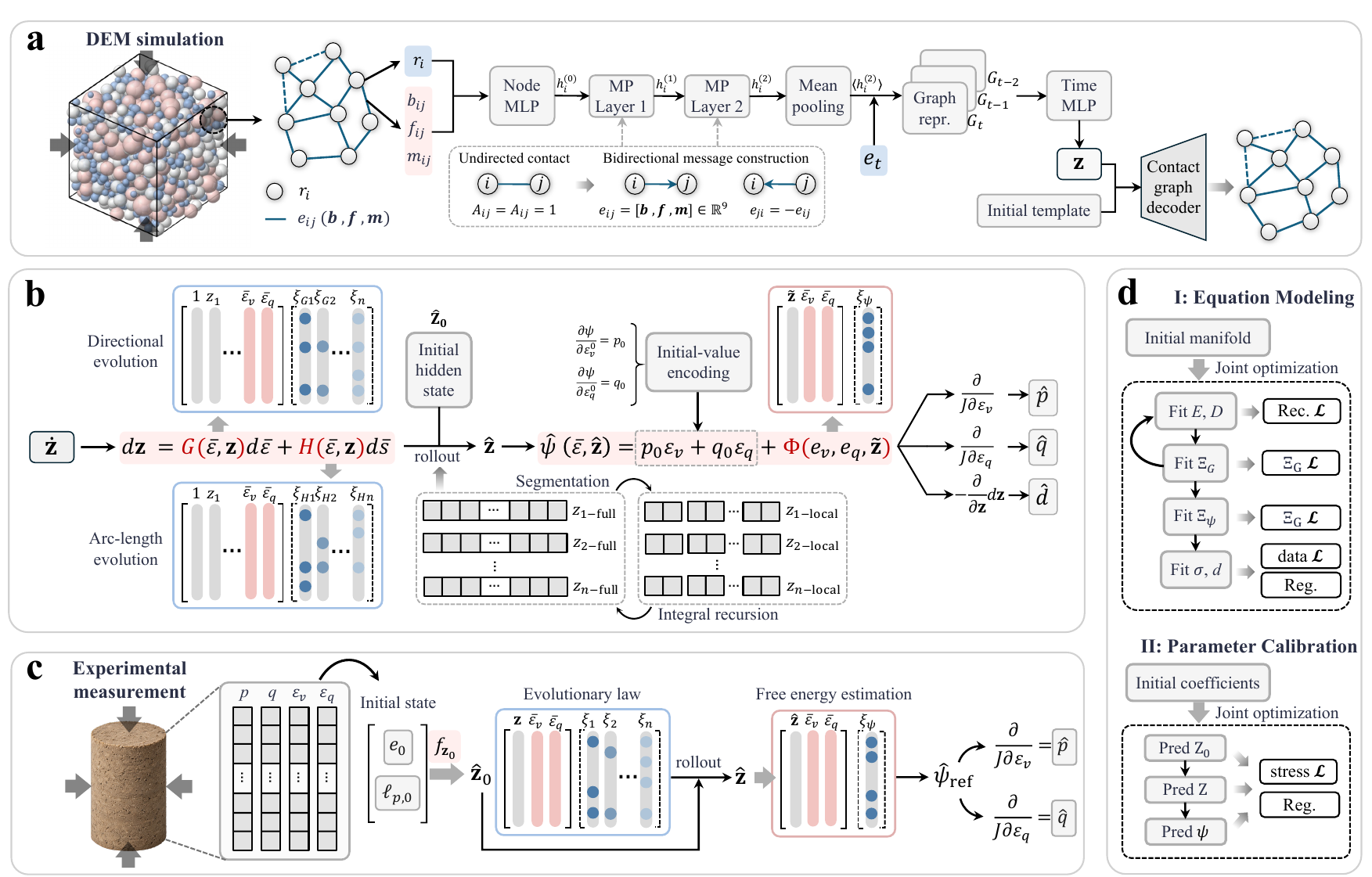}
    \caption{Modelling workflow of GraCoLE: (a) contact-graph encoding and reconstruction; (b) constitutive equation identification; (c) laboratory calibration and prediction; (d) two-stage optimization.}
    \label{fig:framework}
\end{figure}

The thermodynamic relations in Section~\ref{sec:thermodynamic-formulation} specify how stress and dissipation are obtained once the free energy and the evolution of the internal variables are defined. To identify these variables from particle-scale information and use them to predict the macroscopic response under new loading histories, we develop the Granular Contact-Graph Latent Evolution (GraCoLE) framework. Figure~\ref{fig:framework} shows the overall modelling workflow. A sequence of particle contact graphs is compressed into a low-dimensional state, whose coordinates $\mathbf{z}$ serve as the internal variables $\boldsymbol{\xi}$. Strain increments drive the evolution of this state. The current strain and internal state determine the free energy $\psi$, from which the stress components $p$ and $q$ are obtained using Eq.~\eqref{eq:energy-derived-stress}.

The model is constructed in two stages. In Stage I, contact-graph sequences from discrete element method (DEM) simulations and the associated macroscopic responses are used to jointly identify the internal-state representation and the functional forms of the strain-driven evolution law and free energy. In Stage II, macroscopic stress--strain histories from laboratory tests are used to establish a mapping from measurable initial conditions to the initial internal state and to recalibrate the equation coefficients while retaining the identified functional forms. For a new specimen, the calibrated model requires only its measurable macroscopic initial conditions and a prescribed strain history. The calibrated mapping provides the initial internal state $\mathbf{z}_0$, after which the model advances the state and evaluates the stress at each increment.

\subsection{Model training and prediction}
\subsubsection{Equation identification from DEM contact graphs}
\label{sec:dem-equation-identification}

Figure~\ref{fig:framework}(a) shows how the particle configurations obtained from DEM simulations are converted into a sequence of internal states. At each recorded step $t$, particles are represented by nodes with radii $r_i$, and interparticle contacts define undirected edges. A contact between particles $i$ and $j$ has adjacency entries $A_{ij}=A_{ji}=1$. For message passing, each contact is represented in both directions, with the edge attributes oriented consistently with the direction of the message:
\begin{equation}
\mathbf{e}_{ij}
= \bigl[\mathbf{b}_{ij},\mathbf{f}_{ij},\mathbf{m}_{ij}\bigr],
\qquad
\mathbf{e}_{ji}=-\mathbf{e}_{ij},
\label{eq:contact-edge-features}
\end{equation}
where $\mathbf{b}_{ij}$, $\mathbf{f}_{ij}$ and $\mathbf{m}_{ij}$ are the branch vector, contact force and rolling moment, respectively.

The node multilayer perceptron (MLP) maps $r_i$ to an initial node feature $\mathbf{h}_i^{(0)}$. Two message-passing layers then update the node features to $\mathbf{h}_i^{(1)}$ and $\mathbf{h}_i^{(2)}$. Each message is computed from the features of the sending and receiving nodes and the directed edge attributes. The incoming messages are averaged at each receiving node and used to update its features. Mean pooling over all particles gives $\langle\mathbf{h}_i^{(2)}\rangle_i$, which is combined with the current void ratio $e_t$ to obtain the graph representation $G_t$. The temporal MLP takes the representations of the current and two preceding frames to obtain the low-dimensional state $\mathbf{z}_t$:
\begin{equation}
\mathbf{z}_t
=\operatorname{MLP}_{\mathrm{time}}
  \bigl([G_{t-2},G_{t-1},G_t]\bigr).
\label{eq:contact-graph-encoding}
\end{equation}
At the start of each path, the representation $G_0$ is used for any preceding frame outside the recorded sequence. The initial state $\mathbf{z}_0$ is therefore obtained by supplying $G_0$ to all three inputs of the temporal MLP.

The decoder uses $\mathbf{z}_t$ together with a template constructed from the initial particle configuration. The template contains the initial contact graph and a fixed set of candidate particle pairs selected from the initial particle positions. For each candidate pair, the decoder predicts the probability of contact at step $t$ and reconstructs the nine components of $\mathbf{e}_{ij}$. Contact probabilities are compared with the DEM adjacency entries over all candidate pairs, and edge attributes are compared for pairs that are in contact at step $t$. These reconstruction targets encourage the encoded state to retain information on both contact topology and contact attributes. The resulting sequence of encoded states provides the reference for identifying the strain-driven evolution law.

Constitutive prediction requires an evolution law that advances the internal state from its initial value along a prescribed strain history. The state obtained by integrating this law is denoted by $\widehat{\mathbf{z}}$, distinguishing it from the graph-encoded state $\mathbf{z}$. To accommodate irreversible state changes during loading and unloading, we adopt a rate-independent form motivated by the combination of directional and strain-rate-norm contributions in hypoplasticity \citep{vonWolffersdorff1996}. As illustrated on the left of Fig.~\ref{fig:framework}(b), the internal state evolves according to
\begin{equation}
\mathrm{d}\widehat{\mathbf{z}}
=
\mathbf{G}(\bar{\boldsymbol{\varepsilon}},\widehat{\mathbf{z}})
\,\mathrm{d}\bar{\boldsymbol{\varepsilon}}
+
\mathbf{H}(\bar{\boldsymbol{\varepsilon}},\widehat{\mathbf{z}})
\,\mathrm{d}\bar{s},
\quad
\widehat{\mathbf{z}}_0=\mathbf{z}_0.
\label{eq:strain-driven-evolution}
\end{equation}
The normalised strain measures and arc-length increment are defined as
\begin{equation}
\bar{\boldsymbol{\varepsilon}}
=
\begin{bmatrix}
\varepsilon_v/s_v\\
\varepsilon_q/s_q
\end{bmatrix},
\quad
\mathrm{d}\bar{s}=\frac{\mathrm{d}s}{s_s},
\quad
\mathrm{d}s
=
\sqrt{(\mathrm{d}\varepsilon_v)^2+(\mathrm{d}\varepsilon_q)^2},
\label{eq:strain-arc-length}
\end{equation}
where $s_v$, $s_q$ and $s_s$ are fixed positive normalisation scales. The arc-length increment is thus evaluated in the volumetric--deviatoric strain plane before normalisation.

At a fixed strain and internal state, the directional contribution $\mathbf{G}\,\mathrm{d}\bar{\boldsymbol{\varepsilon}}$ changes sign when the strain increment is reversed. With this term alone, exact reversal of the strain path would retrace the internal-state trajectory and recover its initial value. The arc-length contribution $\mathbf{H}\,\mathrm{d}\bar{s}$ is the same for equal and opposite strain increments evaluated at the same state. It therefore allows the internal state to retain changes after the imposed strain path has been traversed and then retraced. Both contributions are positively homogeneous of degree one in the strain increment, preserving rate independence.

The components of $\mathbf{G}$ and $\mathbf{H}$ are represented using a polynomial candidate library in the current normalised strain and internal state, with total degree at most two. Joint training determines the coefficients and selects the terms retained in the resulting evolution equations.

Once the internal state has been advanced along the strain path, the stress response is obtained from the free energy, as shown on the right of Fig.~\ref{fig:framework}(b). Zero strain marks the start of the loading path, when the specimen may already carry nonzero stresses. To reproduce these stresses, the initial values $p_0$ and $q_0$ are embedded directly in the linear strain terms of the free-energy increment,
\begin{equation}
\widehat{\psi}(\boldsymbol{\varepsilon},\widehat{\mathbf{z}})
=
p_0\varepsilon_v+q_0\varepsilon_q
+
\psi_{\mathrm{res}}\bigl(
\bar{\boldsymbol{\varepsilon}},\widehat{\mathbf{z}}-\mathbf{z}_0
\bigr).
\label{eq:initial-stress-free-energy}
\end{equation}

The residual energy $\psi_{\mathrm{res}}$ is expressed as a linear combination of candidate monomials in the normalised strain $\bar{\boldsymbol{\varepsilon}}$ and the internal-state difference $\widehat{\mathbf{z}}-\mathbf{z}_0$. Omitting the constant term and the two monomials $\bar{\varepsilon}_v$ and $\bar{\varepsilon}_q$ ensures that the residual energy and its strain gradient vanish at the initial state. Consequently,
\begin{equation}
\widehat{\psi}(\mathbf{0},\mathbf{z}_0)=0,
\quad
\left.
\frac{\partial\widehat{\psi}}{\partial\boldsymbol{\varepsilon}}
\right|_{\boldsymbol{\varepsilon}=\mathbf{0},\,\widehat{\mathbf{z}}=\mathbf{z}_0}
=
\begin{bmatrix}
p_0\\
q_0
\end{bmatrix}.
\label{eq:initial-energy-gradient}
\end{equation}
Since $J=1$ at zero strain, Eq.~\eqref{eq:energy-derived-stress} recovers $p_0$ and $q_0$ exactly. The energy parameterisation therefore enforces the initial stresses as a hard constraint for any fitted residual coefficients.

At subsequent states, Eq.~\eqref{eq:energy-derived-stress} gives the stresses from the partial strain derivatives at fixed internal state. The dissipation over an increment is approximated by evaluating the energy gradient in Eq.~\eqref{eq:internal-dissipation} at the midpoint strain and internal state. The resulting expressions are
\begin{equation}
\widehat{p}=\frac{1}{J}\left.\frac{\partial\widehat{\psi}}{\partial\varepsilon_v}\right|_{\widehat{\mathbf{z}}}, \quad \widehat{q}=\frac{1}{J}\left.\frac{\partial\widehat{\psi}}{\partial\varepsilon_q}\right|_{\widehat{\mathbf{z}}}, \quad \widehat{d}=-\left.\frac{\partial\widehat{\psi}}{\partial\widehat{\mathbf{z}}}\right|_{\mathrm{mid}}\cdot\Delta\widehat{\mathbf{z}},
\label{eq:stage1-stress-dissipation}
\end{equation}
where $\Delta\widehat{\mathbf{z}}$ is the change in internal state over the increment.

The constitutive equations are identified using alternating segment-wise and full-path integration. Short segments facilitate optimisation, but repeated initialisation leaves errors accumulated over long loading histories insufficiently constrained. Integration over complete paths constrains these errors, although using it alone can make optimisation difficult and prone to divergence. As illustrated in the lower part of Fig.~\ref{fig:framework}(b), both use the fourth-order Runge--Kutta method, with segments initialised from the corresponding encoded states and complete paths from $\mathbf{z}_0$.

The predicted response is constrained by the DEM stresses, free-energy changes and energy dissipation through
\begin{equation}
\mathcal{L}_{\mathrm{macro}}
= \frac{w_\sigma}{2}
(\mathcal{L}_p + \mathcal{L}_q)
+ w_\psi \mathcal{L}_{\mathrm{energy}}
+ w_d \mathcal{L}_{\mathrm{diss}}
+ w_{\mathrm{neg}} \mathcal{L}_{\mathrm{neg}},
\end{equation}
where $L_p$, $L_q$, $L_{\mathrm{energy}}$ and $L_{\mathrm{diss}}$ are normalised mean squared prediction errors. Free-energy changes are referenced to the initial state of the complete loading path, while dissipation is compared over individual strain increments. The additional term $L_{\mathrm{neg}}$ penalises negative predicted dissipation.

The internal-variable evolution is also constrained by the contact information. A one-step state loss $L_z$ compares the state advanced from each encoded state with the next encoded state. A reconstruction loss $L_{\mathrm{rec}}$ accounts for discrepancies in contact presence, branch vectors, contact forces and rolling moments. Together with a penalty $R$ on the mean absolute values of the active coefficients, these constraints give
\begin{equation}
\begin{aligned}
L_{\mathrm{seg}}
&=L_{\mathrm{macro}}^{\mathrm{seg}}
+w_zL_z+w_{\mathrm{rec}}L_{\mathrm{rec}}+w_1R,\\
L_{\mathrm{full}}
&=L_{\mathrm{macro}}^{\mathrm{full}}.
\end{aligned}
\label{eq:stage1-training-loss}
\end{equation}

As summarised in the upper part of Fig.~\ref{fig:framework}(d), the contact-graph representation and constitutive coefficients are first optimised jointly. After an initial optimisation period, coefficients below prescribed thresholds are periodically removed to obtain sparse evolution and free-energy equations \citep{ZhuEtAl2026FLARE}. The graph networks and selected terms are then fixed, and the remaining coefficients are refined against the macroscopic response and one-step state evolution. The identified equation forms, fitted coefficients and normalisation scales are transferred to Stage II.

\subsubsection{Parameter calibration and stress prediction}
\label{sec:parameter-calibration-and-prediction}
Stage~I identifies the evolution law and free-energy expression from DEM data and obtains the initial internal state by encoding the initial contact graph. With only macroscopic observations available in the laboratory tests, Stage~II estimates the initial internal state from measurable specimen conditions. As shown in Fig.~\ref{fig:framework}(c), the estimated state is advanced along the measured strain path, and the stresses obtained from the free-energy derivatives are compared with the measured stresses. The initial-state estimate is given by a polynomial mapping of the initial void ratio $e_0$ and a logarithmic measure of the initial mean effective stress $p_0$,
\begin{equation}
\widehat{\mathbf{z}}_0=f_{\mathbf{z}_0}(e_0,\ell_{p,0}), \quad \ell_{p,0}=\ln\!\left(\frac{p_0}{100\,\mathrm{kPa}}\right).
\label{eq:initial-state-map}
\end{equation}
As shown in the lower part of Fig.~\ref{fig:framework}(d), calibration starts from the polynomial terms and coefficients identified in Stage~I. An independent initial internal state is first estimated for each calibration test by fitting its measured stress history jointly with the coefficients of the evolution law and free-energy expression. These state estimates serve as targets for a ridge regression that initialises the map in Eq.~\eqref{eq:initial-state-map}. The coefficients of the initial-state map, evolution law and free-energy expression are then jointly updated using the states supplied by the map. Both fits use the calibration loss
\begin{equation}
\mathcal{L}_{\mathrm{cal}}=\mathcal{L}_{\sigma}+w_{\Delta}\mathcal{L}_{\Delta\sigma},
\label{eq:stage2-calibration-loss}
\end{equation}
where $\mathcal{L}_{\sigma}$ and $\mathcal{L}_{\Delta\sigma}$ are the normalised mean squared errors in $(p,q)$ and $(\Delta p,\Delta q)$, respectively, evaluated over complete loading paths and averaged with equal weight across tests. The weight $w_{\Delta}$ controls the contribution of the stress-increment error. During joint calibration, terms with coefficient magnitudes below a prescribed threshold are pruned.

For offline prediction along a prescribed strain path (Fig.~\ref{fig:framework}(c)), the initial void ratio $e_0$ and mean effective stress $p_0$ determine $\widehat{\mathbf{z}}_0$ through Eq.~\eqref{eq:initial-state-map}. The initial-stress terms in Eq.~\eqref{eq:initial-stress-free-energy} ensure exact recovery of $p_0$ and $q_0$ at the start of the path. For each subsequent strain increment, the calibrated evolution law in Eq.~\eqref{eq:strain-driven-evolution} is integrated from the preceding internal state using the fourth-order Runge--Kutta method. The predicted stresses $\widehat{p}$ and $\widehat{q}$ are then obtained from Eq.~\eqref{eq:energy-derived-stress} at the updated strain and internal state.

\section{Model application}
\label{sec:model-application}
To evaluate the proposed approach, constitutive models for Karlsruhe fine sand are developed and tested using laboratory data and DEM simulations. The measured macroscopic responses from the Karlsruhe fine sand database \citep{WichtmannTriantafyllidis2016a,WichtmannTriantafyllidis2016b} provide calibration targets for the DEM simulations and guide the design of the simulated loading paths. In Stage~I, the resulting contact graphs and simulated macroscopic responses are used to identify the internal variables, their evolution law and the free-energy expression. In Stage~II, the initial-state map and the coefficients of the identified equations are calibrated directly against laboratory measurements. Stress predictions are then compared with measurements from tests withheld from Stage~II calibration.

\subsection{Drained response modeling}
\label{sec:drained-response}
\begin{figure}[H]
    \centering
    \includegraphics[width=0.4\linewidth]{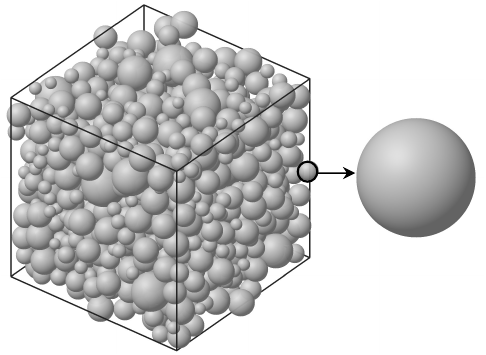}
    \caption{Schematic illustration of the drained DEM specimen.}
    \label{fig:drained-specimen}
\end{figure}

The drained DEM specimen shown in Fig.~\ref{fig:drained-specimen} was prepared in YADE \citep{SmilauerEtAl2021} by isotropically consolidating 1,000 polydisperse spheres in a periodic cell. The particle-size distribution was approximated from the measured Karlsruhe fine sand grading reported by \citet{WichtmannTriantafyllidis2016a}, with all particle diameters scaled by a factor of 70. Interparticle contacts were represented by a cohesionless elastic--frictional law with rolling resistance \citep{BourrierEtAl2013}. A contact parameter set was selected for drained loading based on normalised errors in deviatoric stress and volumetric strain relative to the corresponding KFS measurements. The calibrated parameters are given in Table~\ref{tab:drained-dem-parameters}.

\begin{table}[htbp]
    \centering
    \small
    \caption{DEM contact parameters used in the drained simulations
    ($E$: elastic modulus parameter;
    $\nu$: contact stiffness parameter;
    $\mu$: interparticle friction coefficient;
    $\alpha_{\mathrm{Kr}}$: rolling stiffness coefficient;
    $\eta_{\mathrm{roll}}$: rolling strength coefficient).}
    \label{tab:drained-dem-parameters}
    \begin{tabular*}{0.7\textwidth}{@{\extracolsep{\fill}}ccccc@{}}
        \hline
        $E$ (MPa) & $\nu$ & $\mu$ & $\alpha_{\mathrm{Kr}}$ & $\eta_{\mathrm{roll}}$ \\
        \hline
        400 & 0.30 & 0.49 & 0.10 & 0.50 \\
        \hline
    \end{tabular*}
\end{table}

\begin{figure}[H]
    \centering
    \includegraphics[width=0.8\linewidth]{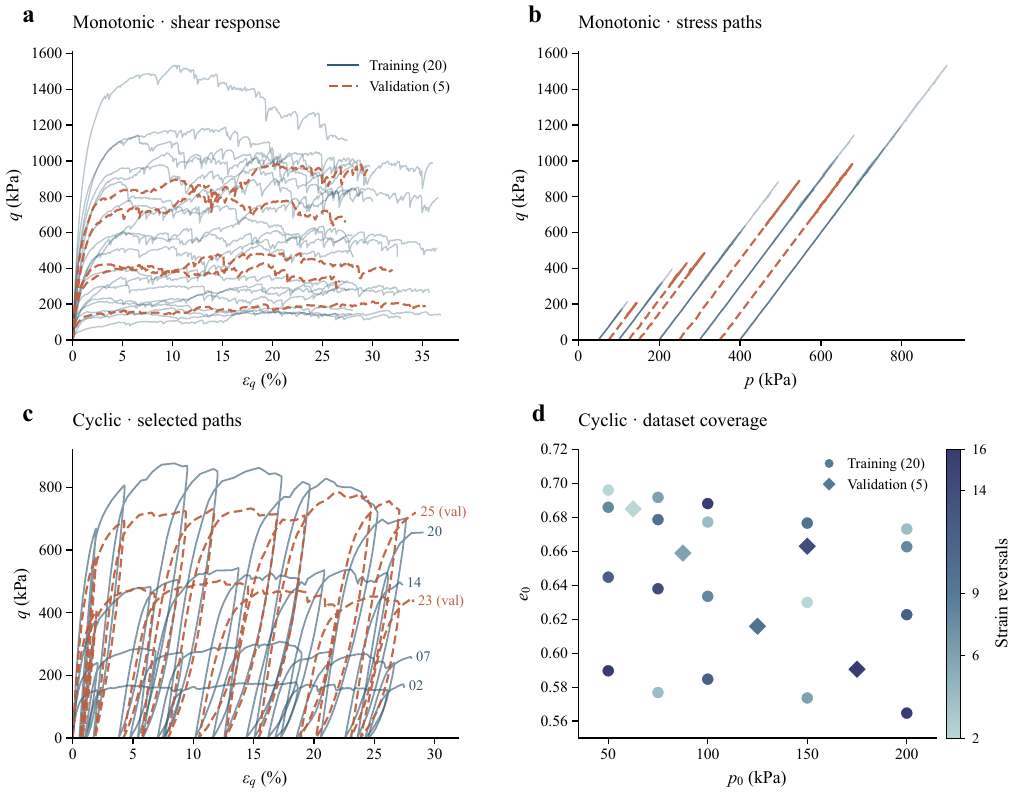}
    \caption{Drained DEM loading paths and dataset coverage.}
    \label{fig:drained-paths}
\end{figure}

The calibrated contact parameter sets in Table~\ref{tab:drained-dem-parameters} were used to generate the drained DEM dataset for Stage~I. Following isotropic consolidation, the lateral effective stress was held constant during loading. The monotonic paths consisted of continuous axial compression, with the resulting $q$--$\varepsilon_q$ responses and $p$--$q$ stress paths shown in Fig.~\ref{fig:drained-paths}(a,b). The cyclic paths included one to eight unloading--reloading cycles, with unloading initiated at prescribed axial strains and continued until $q$ approached zero. Fig.~\ref{fig:drained-paths}(c) shows representative cyclic responses, and Fig.~\ref{fig:drained-paths}(d) shows the distribution of $p_0$, $e_0$ and strain reversal counts across all cyclic paths. Each loading programme comprised 25 paths. The 20 training paths combined five nominal values of $p_0$ with four target relative densities, and five additional combinations were reserved for validation. Table~\ref{tab:drained-dem-paths} summarises the dataset.
\begin{table}[htbp]
\centering
\small
\caption{Distribution of drained DEM loading paths.}
\label{tab:drained-dem-paths}
\begin{tabular}{@{}llrccc@{}}
\hline
Loading & Split & Paths & Nominal $p_0$ (kPa) & Simulated $e_0$ range & Reversals \\
\hline
Monotonic & Training   & 20 & 50, 100, 200, 300, 400 & $0.564$--$0.846$ & $0$ \\
Monotonic & Validation &  5 & 75, 125, 150, 250, 350 & $0.609$--$0.785$ & $0$ \\
Cyclic    & Training   & 20 & 50, 75, 100, 150, 200  & $0.565$--$0.696$ & $2-16$\\
Cyclic    & Validation &  5 & 62.5, 87.5, 125, 150, 175 & $0.591$--$0.685$ & $2,6,10,14,16$ \\
\hline
\end{tabular}
\end{table}

\begin{figure}[htbp]
    \centering
    \includegraphics[width=0.9\linewidth]{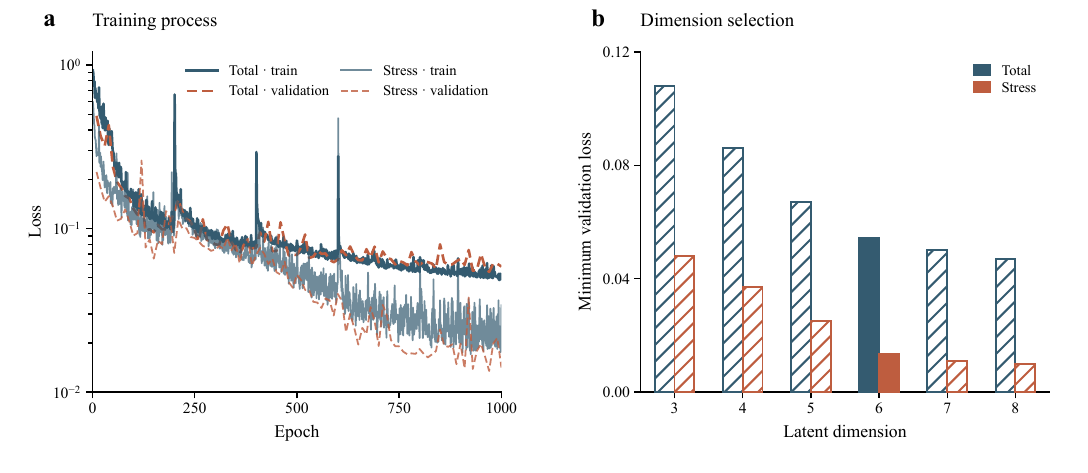}
    \caption{Stage~I training and latent dimension selection for the drained model.}
    \label{fig:drained-dimension}
\end{figure}

The contact graphs and macroscopic responses from the drained DEM training paths were used to identify the constitutive equations in Stage~I. The encoder, decoder and polynomial coefficients were optimised jointly using the settings in Table~\ref{tab:drained-stage1-settings}. Fig.~\ref{fig:drained-dimension}(a) shows that the total loss and the full-path stress loss decreased rapidly in the early epochs. Each pruning step produced a temporary rise in the training losses, followed by a decrease as joint optimisation continued with the retained terms. Over the four pruning steps, the number of active coefficients fell from 162 to 20 in the free-energy expression and from 810 to 200 in the evolution law. The recovery after each step and the overall decline in validation loss support the choice of pruning threshold. To determine the number of internal variables, Fig.~\ref{fig:drained-dimension}(b) compares the minimum validation losses for latent dimensions from three to eight. The reductions in both losses become smaller beyond six dimensions, so six internal variables were retained.

\begin{table}[htbp]
    \centering
    \caption{Stage~I training settings for the model.}
    \label{tab:drained-stage1-settings}
    \begin{tabular*}{0.8\textwidth}{@{\extracolsep{\fill}}ll@{}}
        \hline
        Setting & Value \\
        \hline
        Polynomial degrees & 2 (evolution), 3 (free energy) \\
        Epochs & 1,000 \\
        Learning rates & $10^{-4}$ (networks), $10^{-3}$ (coefficients) \\
        Segments per path & 10 \\
        Pruning frequency & 200 \\
        Pruning threshold & 0.03 \\
        \hline
        \multicolumn{2}{@{}l}{Loss weights} \\
        $(w_\sigma,w_\psi)$ & $(1.00,0.10)$ \\
        $(w_d,w_{\mathrm{neg}})$ & $(0.05,0.05)$ \\
        $(w_z,w_{\mathrm{rec}},w_1)$ & $(0.10,0.01,10^{-5})$ \\
        \hline
    \end{tabular*}
\end{table}
\begin{figure}[htbp]
    \centering
    \includegraphics[width=\linewidth]{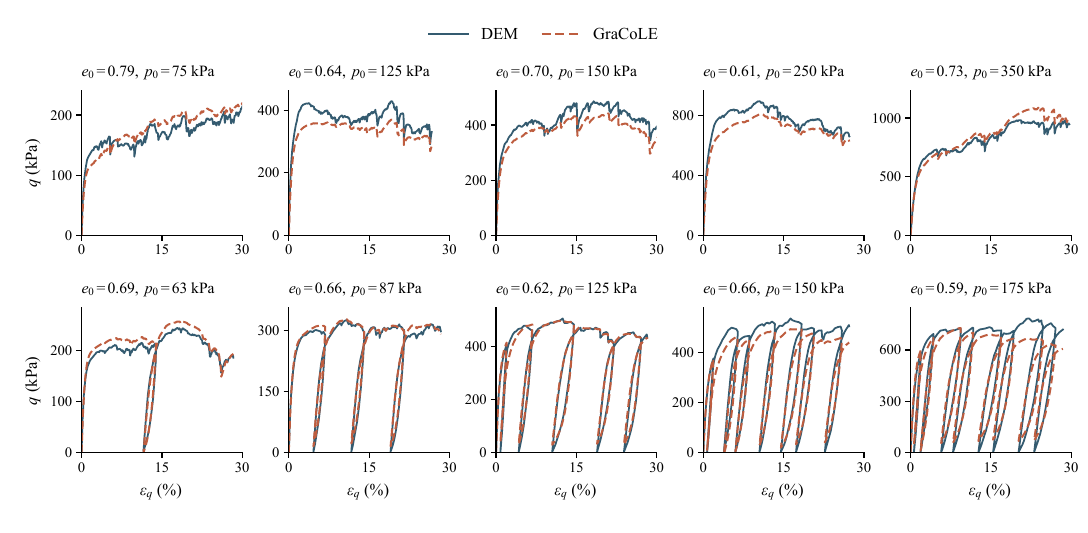}
    \caption{Drained DEM validation under monotonic (top) and cyclic (bottom) loading.}
    \label{fig:drained-dem-validation}
\end{figure}

The six-variable model was evaluated on five monotonic and five cyclic DEM validation paths. For each path, the initial contact graph provided the initial internal state, which was then advanced along the prescribed strain history. Fig.~\ref{fig:drained-dem-validation} shows that GraCoLE accurately predicts the overall deviatoric stress response across both loading programmes. Under monotonic loading, the predictions capture stress mobilisation and the subsequent post-peak evolution. Under cyclic loading, they closely follow the DEM response through successive unloading and reloading branches, including paths with up to eight cycles.

The evolution law and free-energy function identified in Stage~I provided the starting point for calibration against the drained KFS tests. Following Section~\ref{sec:parameter-calibration-and-prediction}, the measured stress histories were used to calibrate the mapping from observable initial conditions to the initial internal state and to refine the coefficients of both expressions jointly. The laboratory dataset comprised eight monotonic (TMD) and seven cyclic (TMCD) tests. As listed in Table~\ref{tab:drained-kfs-split}, seven complete paths were assigned to calibration, four to validation for model selection and four to offline testing. In the table, $I_{D0}$ is the initial relative density, and $\Delta\varepsilon_a$ is the prescribed axial strain interval between successive unloading--reloading cycles in the TMCD tests \citep{WichtmannTriantafyllidis2016b}.

\begin{table}[htbp]
    \centering
    \caption{Drained KFS laboratory tests and Stage~II data split.}
    \label{tab:drained-kfs-split}
    \small
    \begin{tabular*}{0.8\textwidth}{@{\extracolsep{\fill}}llrrrr@{}}
        \hline
        Set & Test ID & $e_0$ & $I_{D0}$ & $p_0$ (kPa) & $\Delta\varepsilon_a$ (\%) \\
        \hline
        Training   & TMD3  & 0.975 & 0.21 & 201.8 & -- \\
                   & TMD12 & 0.817 & 0.63 & 101.0 & -- \\
                   & TMD15 & 0.799 & 0.68 & 392.4 & -- \\
                   & TMD18 & 0.748 & 0.81 & 201.2 & -- \\
                   & TMCD1 & 0.962 & 0.24 & 100.2 & 2 \\
                   & TMCD3 & 0.701 & 0.94 & 100.4 & 2 \\
                   & TMCD6 & 0.810 & 0.65 & 202.1 & 2 \\
        \hline
        Validation & TMD8  & 0.859 & 0.52 & 200.1 & -- \\
                   & TMD13 & 0.818 & 0.63 & 200.4 & -- \\
                   & TMCD2 & 0.829 & 0.60 & 100.0 & 2 \\
                   & TMCD4 & 0.820 & 0.62 &  99.9 & 6 \\
        \hline
        Testing    & TMD14 & 0.814 & 0.64 & 299.0 & -- \\
                   & TMD23 & 0.706 & 0.92 & 200.5 & -- \\
                   & TMCD5 & 0.821 & 0.62 & 100.4 & 12 \\
                   & TMCD7 & 0.814 & 0.64 &  50.0 & 2 \\
        \hline
    \end{tabular*}
\end{table}

\begin{figure}[htbp]
    \centering
    \includegraphics[width=\linewidth]{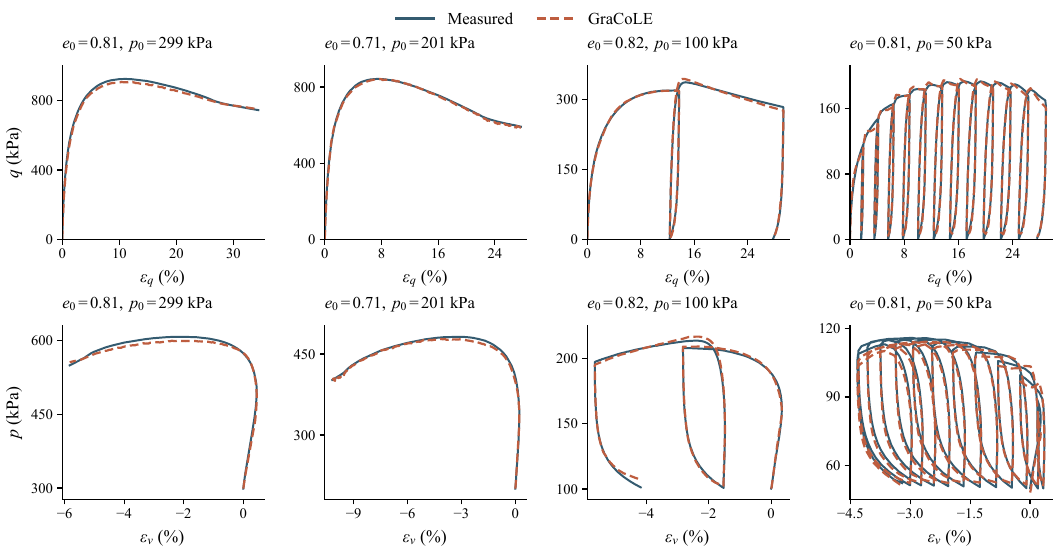}
    \caption{Stress predictions for the drained laboratory test set.}
    \label{fig:drained-laboratory}
\end{figure}

Fig.~\ref{fig:drained-laboratory} compares the predicted and measured responses for the two monotonic and two cyclic tests listed in the test subset of Table~\ref{tab:drained-kfs-split}. Each prediction started at the first measurement. The observed $e_0$ and $p_0$ determined $\widehat{\mathbf{z}}_0$ through Eq.~\eqref{eq:initial-state-map}, and the measured $p_0$ and $q_0$ set the initial stresses. The calibrated model then predicted the stresses along the prescribed strain history from these macroscopic initial conditions. The predicted $q$--$\varepsilon_q$ and $p$--$\varepsilon_v$ curves agree closely with the measurements. GraCoLE accurately captures stress mobilisation and post-peak softening in the monotonic tests and the changes in both stress components during unloading and reloading in the cyclic tests.

\subsection{Undrained response modeling}
\label{sec:undrained-response}

In preliminary constant-volume simulations of KFS, assemblies of spherical particles underestimated the decrease in mean effective stress during shearing. Difficulties in reproducing measured undrained responses with ideal spheres have also been reported by \citet{KeishingHanley2020}. Comparative DEM studies have shown that explicitly representing non-spherical grain geometry can improve agreement with laboratory measurements under cyclic undrained loading \citep{MohamedEtAl2025}. In the preliminary KFS simulations, clumped particles also gave closer agreement with the measured stress paths. Each grain was therefore represented by a rigid clump of two equal, partially overlapping spheres \citep{JiangEtAl2018}.

\begin{figure}[H]
    \centering
    \includegraphics[width=0.4\linewidth]{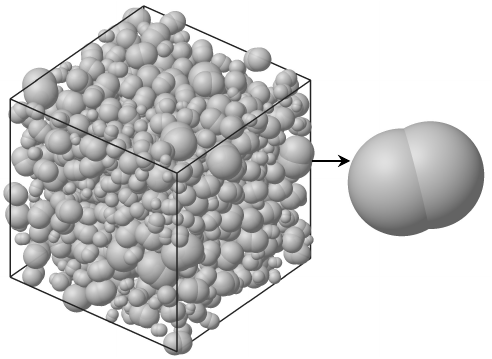}
    \caption{Undrained DEM specimen with two-sphere clumps.}
    \label{fig:undrained-specimen}
\end{figure}

The specimen shown in Fig.~\ref{fig:undrained-specimen} comprised 1,000 clumps isotropically consolidated in a periodic cell. Each clump had a length-to-width ratio of 1.275, and the volume-equivalent diameters followed the scaled KFS grading used in Section~\ref{sec:drained-response}. Each clump was represented by a single node in the contact graph. The cohesionless elastic--frictional contact law with rolling resistance was retained. A contact parameter set was selected for undrained loading based on normalised errors in $p$ and $q$ relative to the corresponding KFS measurements. Table~\ref{tab:undrained-dem-parameters} lists the selected values.

\begin{table}[htbp]
    \centering
    \small
    \caption{DEM contact parameters used in the undrained simulations.}
    \label{tab:undrained-dem-parameters}
    \begin{tabular*}{0.8\textwidth}{@{\extracolsep{\fill}}ccccc@{}}
        \hline
        $E$ (MPa) & $\nu$ & $\mu$ & $\alpha_{\mathrm{Kr}}$ & $\eta_{\mathrm{roll}}$ \\
        \hline
        400 & 0.20 & 0.76 & 0.10 & 0.50 \\
        \hline
    \end{tabular*}
\end{table}

\begin{figure}[ht]
    \centering
    \includegraphics[width=0.8\linewidth]{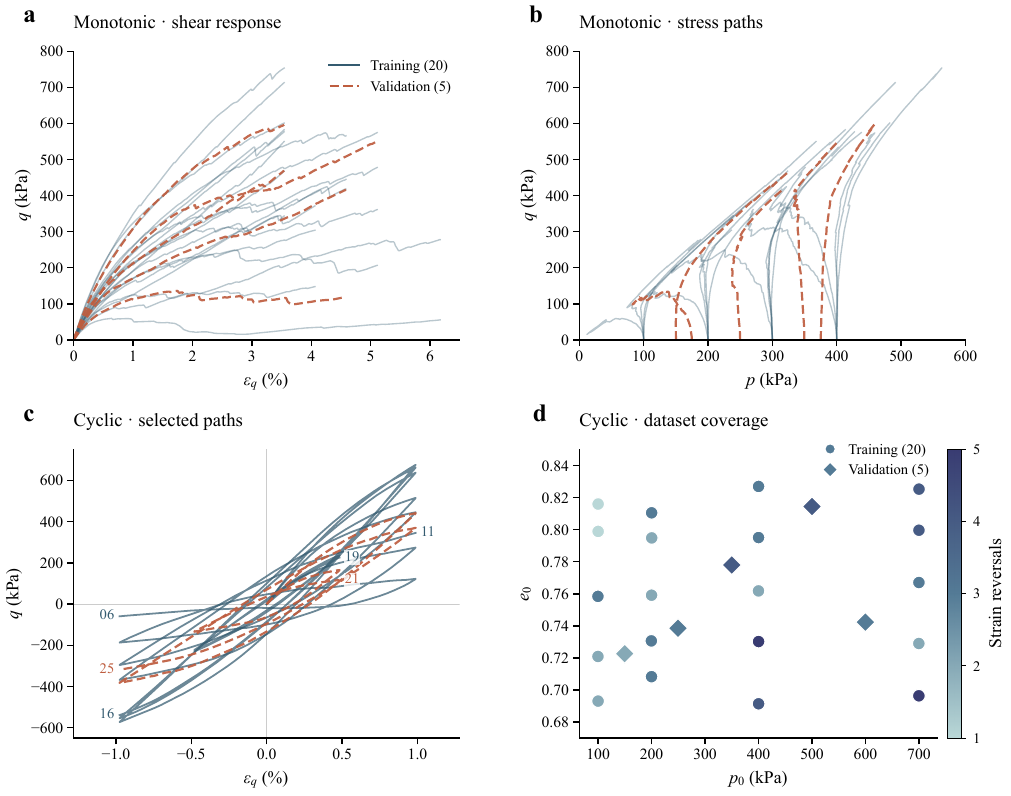}
    \caption{Undrained DEM loading paths and dataset coverage.}
    \label{fig:undrained-paths}
\end{figure}

The calibrated contact parameters in Table~\ref{tab:undrained-dem-parameters} were used to generate the DEM dataset under constant-volume conditions. Fig.~\ref{fig:undrained-paths}(a,b) shows the $q$--$\varepsilon_q$ responses and $p$--$q$ stress paths obtained from monotonic axial compression. In the cyclic simulations, the axial strain was reversed at prescribed limits. Fig.~\ref{fig:undrained-paths}(c,d) shows representative cyclic responses and the coverage of $p_0$, $e_0$ and the number of strain reversals. The split followed Section~\ref{sec:drained-response}, with 20 training and five validation paths for each loading programme. Table~\ref{tab:undrained-dem-paths} summarises the initial conditions and reversal counts.

\begin{table}[htbp]
    \centering
    \small
    \caption{Distribution of undrained DEM loading paths.}
    \label{tab:undrained-dem-paths}
    \begin{tabular}{@{}llrccc@{}}
        \hline
        Loading & Split & Paths & Nominal $p_0$ (kPa) & Simulated $e_0$ range & Reversals \\
        \hline
        Monotonic & Training   & 20 & 100, 200, 300, 400      & $0.721$--$0.858$ & 0 \\
        Monotonic & Validation &  5 & 150, 175, 250, 350, 375 & $0.746$--$0.833$ & 0 \\
        Cyclic    & Training   & 20 & 100, 200, 400, 700      & $0.691$--$0.827$ & 1--5 \\
        Cyclic    & Validation &  5 & 150, 250, 350, 500, 600 & $0.723$--$0.814$ & 2--4 \\
        \hline
    \end{tabular}
\end{table}

\begin{figure}[!h]
    \centering
    \includegraphics[width=0.9\linewidth]{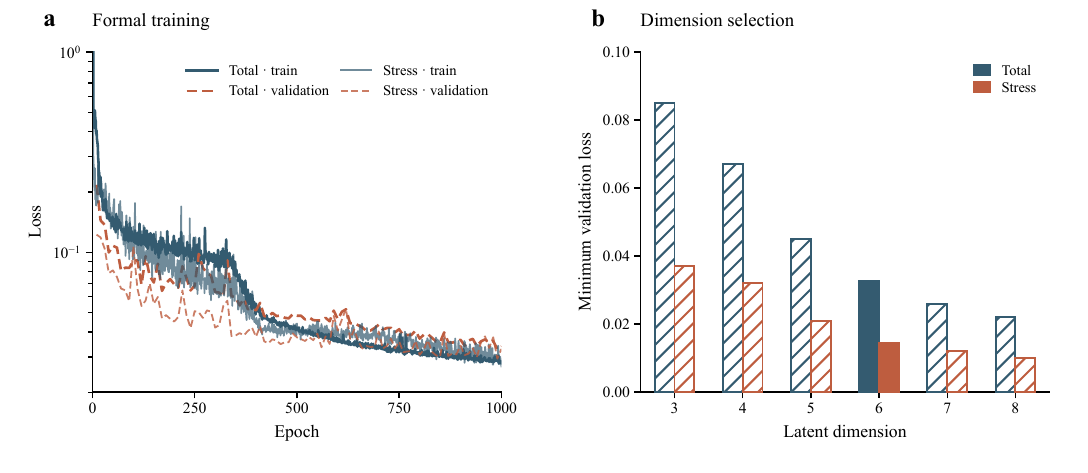}
    \caption{Stage~I training and latent dimension selection for the undrained model.}
    \label{fig:undrained-dimension}
\end{figure}

The undrained DEM contact graphs and their associated macroscopic responses were used for Stage~I training. At constant volume, $\mathrm{d}\varepsilon_v=0$, so the evolution law in Eq.~\eqref{eq:strain-driven-evolution} advances the internal state through the signed deviatoric strain increment and the arc-length increment $\mathrm{d}\bar{s}=|\mathrm{d}\varepsilon_q|/s_s$. The mean effective stress is obtained from the volumetric derivative of the free energy in Eq.~\eqref{eq:energy-derived-stress}. Joint optimisation used the settings in Table~\ref{tab:drained-stage1-settings}. As shown in Fig.~\ref{fig:undrained-dimension}(a), the total and full-path stress losses decreased over training. Successive pruning reduced the number of active coefficients from 162 to 103 in the free-energy expression and from 540 to 285 in the evolution law, while the validation losses continued to decrease overall. Fig.~\ref{fig:undrained-dimension}(b) shows that the reductions in minimum validation loss become smaller beyond six dimensions. Six internal variables were therefore retained.

\begin{figure}[!t]
    \centering
    \includegraphics[width=\linewidth]{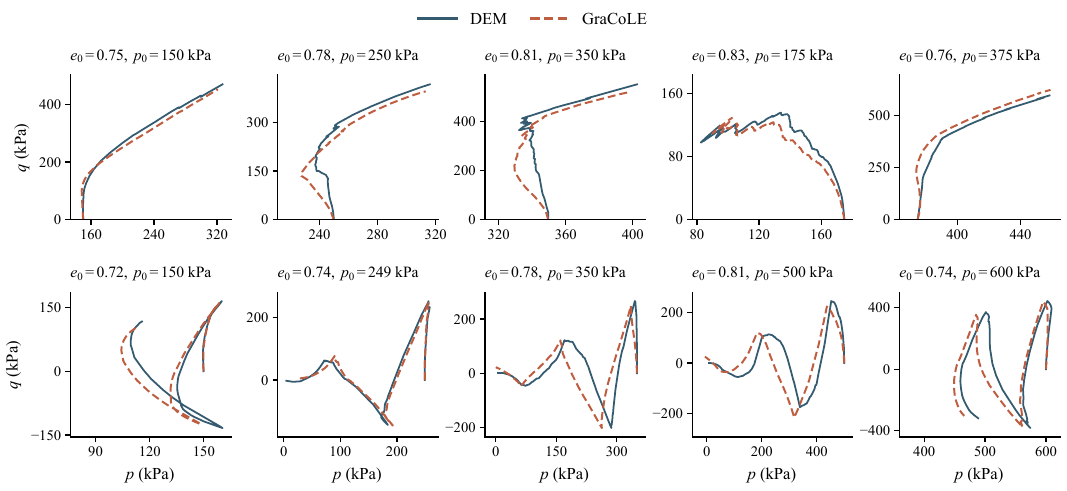}
    \caption{Undrained DEM validation under monotonic (top) and cyclic (bottom) loading.}
    \label{fig:undrained-dem-validation}
\end{figure}

The six-variable model was evaluated on five monotonic and five cyclic DEM validation paths. For each path, the initial contact graph supplied the initial internal state, which was then advanced along the prescribed strain history. Fig.~\ref{fig:undrained-dem-validation} shows that GraCoLE accurately predicts the overall effective stress paths under both loading programmes. Under monotonic loading, the predictions capture the changes in mean effective stress as deviatoric stress develops. Under cyclic loading, the predicted $p$--$q$ paths closely follow the DEM response through successive strain reversals.

The evolution law and free-energy function identified in Stage~I provided the starting point for calibration against the undrained KFS tests. Following Section~\ref{sec:drained-response}, the measured stress histories were used to calibrate the initial-state map and refine the inherited coefficients jointly. The dataset comprised six monotonic (TMU) and eight cyclic (TCUE) tests \citep{WichtmannTriantafyllidis2016a,WichtmannTriantafyllidis2016b}. Table~\ref{tab:undrained-kfs-split} lists the eight training, three validation and three test paths. The prescribed axial strain amplitude in the cyclic tests is denoted by $\varepsilon_a^{\mathrm{amp}}$.

\begin{table}[htbp]
    \centering
    \small
    \caption{Undrained KFS laboratory tests and Stage~II data split.}
    \label{tab:undrained-kfs-split}
    \begin{tabular*}{0.8\textwidth}{@{\extracolsep{\fill}}llrrrr@{}}
        \hline
        Set & Test ID & $e_0$ & $I_{D0}$ & $p_0$ (kPa) & $\varepsilon_a^{\mathrm{amp}}$ (\%) \\
        \hline
        Training   & TMU1   & 0.828 & 0.60 & 100.5 & -- \\
                   & TMU4   & 0.819 & 0.62 & 401.3 & -- \\
                   & TMU5   & 0.946 & 0.29 & 200.0 & -- \\
                   & TMU6   & 0.728 & 0.86 & 200.1 & -- \\
                   & TCUE15 & 0.944 & 0.29 & 199.8 & 1.0 \\
                   & TCUE17 & 0.698 & 0.94 & 199.8 & 1.0 \\
                   & TCUE22 & 0.686 & 0.98 &  99.4 & 1.0 \\
                   & TCUE23 & 0.674 & 1.01 & 699.4 & 1.0 \\
        \hline
        Validation & TMU2   & 0.814 & 0.64 & 198.4 & -- \\
                   & TCUE16 & 0.804 & 0.66 & 199.4 & 1.0 \\
                   & TCUE18 & 0.812 & 0.64 & 100.3 & 1.0 \\
        \hline
        Testing    & TMU3   & 0.822 & 0.62 & 300.5 & -- \\
                   & TCUE19 & 0.814 & 0.64 & 700.0 & 1.0 \\
                   & TCUE20 & 0.816 & 0.63 & 200.8 & 0.5 \\
        \hline
    \end{tabular*}
\end{table}

\begin{figure}[htbp]
    \centering
    \includegraphics[width=0.9\linewidth]{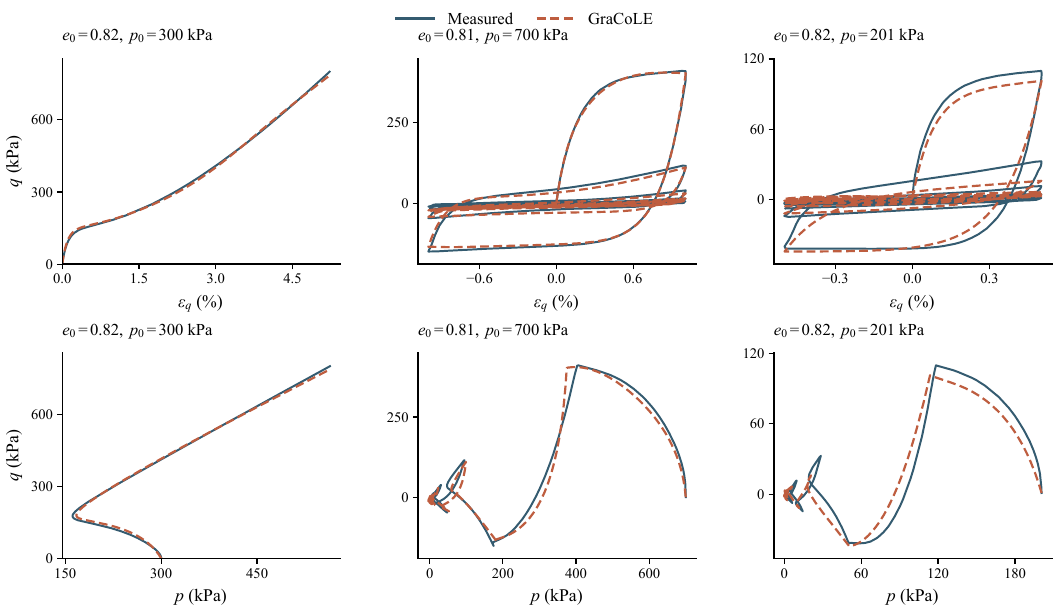}
    \caption{Stress predictions for the undrained laboratory test set.}
    \label{fig:undrained-laboratory}
\end{figure}

Fig.~\ref{fig:undrained-laboratory} compares the predicted and measured responses for TMU3, TCUE19 and TCUE20. As in the drained cases, each prediction started from the measured $e_0$, $p_0$ and $q_0$ and proceeded along the prescribed strain history. The predicted $q$--$\varepsilon_q$ curves and $p$--$q$ paths agree closely with the measurements over the retained portions of the tests. GraCoLE accurately captures the evolution of effective stress during monotonic compression and the changes in both stress components through successive strain reversals in the cyclic tests.

\section{Model validation}
\label{sec:model-validation}

The preceding section established the calibrated GraCoLE models and evaluated their stress predictions along prescribed strain histories. To clarify how the learned internal state contributes to these predictions, we examine how the internal variables evolve during loading, how their initial values relate to the measured initial conditions, and how their evolution affects the predicted stresses. We then embed the calibrated models in a finite-element formulation to assess their use in boundary-value analyses. The homogeneous simulations assess agreement with measured specimen responses under the applied boundary conditions, and the nonuniform simulations examine the predicted load--settlement response and the development of spatial strain fields.

\subsection{Interpretation of the internal variables}
\begin{figure}[!t]
    \centering
    \includegraphics[width=\linewidth]{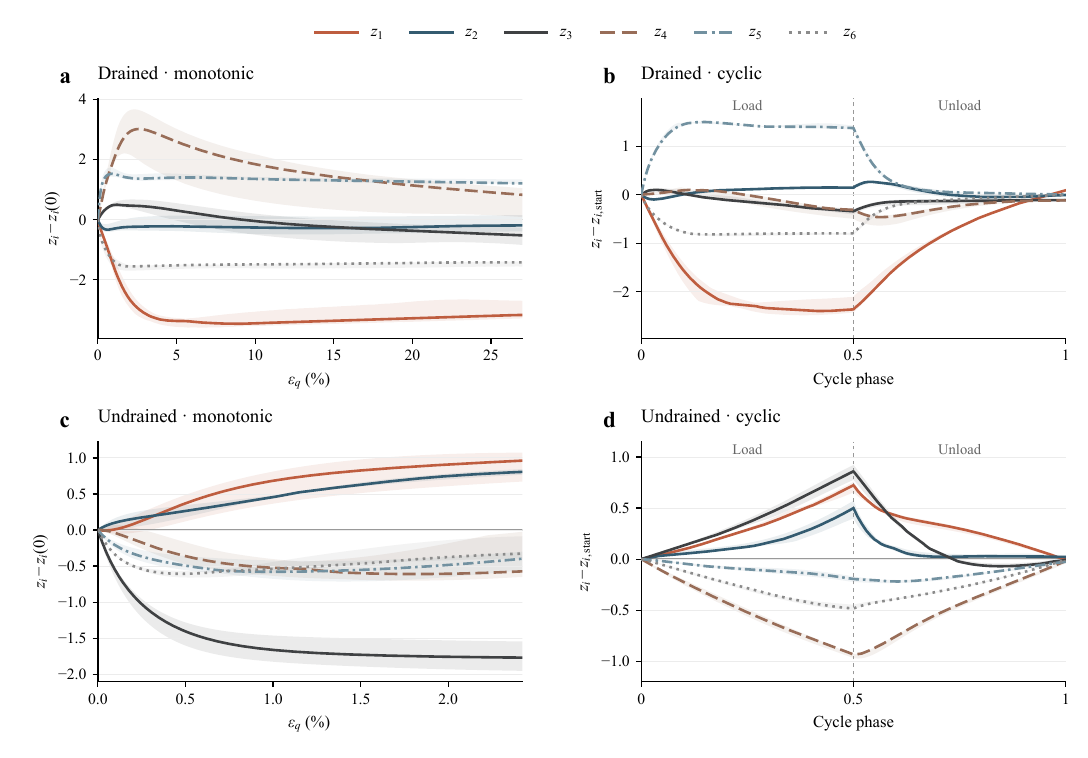}
    \caption{Internal-variable evolution under monotonic and cyclic loading.}
    \label{fig:state-evolution}
\end{figure}

Figure~\ref{fig:state-evolution} shows the evolution of the six internal variables relative to the beginning of each monotonic test or loading cycle, with solid curves representing the medians and shaded bands indicating the interquartile ranges. The magnitude of the net deviatoric strain increment relative to the accumulated absolute increment ranges from 45--82\% in the drained cyclic tests, compared with 0.3--2.9\% in the undrained tests. The drained cyclic paths thus involve progressive shearing interrupted by local strain reversals. The characteristic evolution of $z_1$, $z_5$ and $z_6$ under monotonic shearing is reproduced during cyclic loading, with much of the state change reversed during unloading (Fig.~\ref{fig:state-evolution}(a,b)). Under undrained conditions, monotonic shearing and the cyclic loading branches involve the same combination of directional and arc-length contributions in Eq.~\eqref{eq:strain-driven-evolution}. Five of the six internal variables consequently exhibit similar directions of evolution, whereas $z_3$ evolves in opposite directions (Fig.~\ref{fig:state-evolution}(c,d)), reflecting the dependence of the evolution law on the current strain and internal state. More fundamentally, the different responses of the directional and arc-length terms to strain reversal allow the internal variables to exhibit both reversible changes within individual cycles and progressive evolution over successive cycles. This is exemplified by the net decrease in $z_3$ over the complete loading histories of all eight undrained cyclic tests.

\begin{figure}[t]
    \centering
    \includegraphics[width=\linewidth]{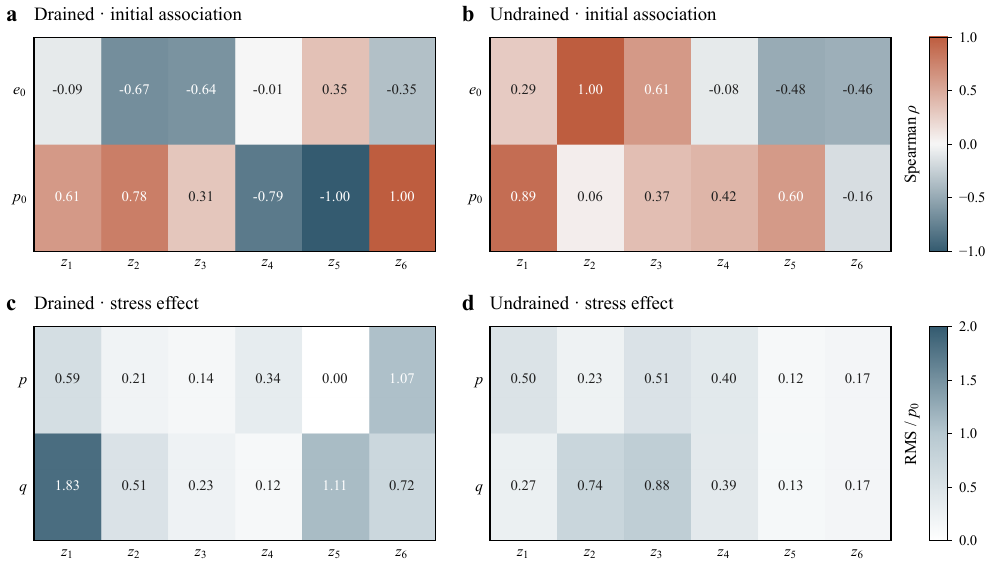}
    \caption{Internal-variable correlations with initial conditions and their effects on predicted stresses.}
    \label{fig:state-associations}
\end{figure}

The association between the initial internal state and measurable material conditions is examined in Fig.~\ref{fig:state-associations}(a,b) using the Spearman rank correlation coefficient, which measures the strength and direction of monotonic associations. In the drained model, the initial values of $z_5$ and $z_6$ exhibit perfect but opposite rank correlations with $p_0$, whereas in the undrained model, the strongest associations with $e_0$ and $p_0$ occur for $z_2$ and $z_1$, respectively. These results reveal different representations of the initial material conditions within the two learned internal states.

The association with initial conditions, however, does not necessarily reflect the role of an internal variable in subsequent stress evolution. Figure~\ref{fig:state-associations}(c,d) examines this role by fixing each variable at its initial value while retaining the original strain history and the trajectories of the remaining variables. The direct effect is quantified by the root mean square of the resulting stress change normalised by $p_0$, with the median reported across tests. Despite their similarly strong associations with $p_0$, $z_5$ and $z_6$ in the drained model exhibit distinct mechanical roles: the evolution of $z_5$ primarily affects $q$, whereas that of $z_6$ produces the largest direct effect on $p$. In the undrained model, $z_3$ exhibits a strong influence on both stress invariants despite its comparatively weaker associations with the initial conditions. Its distinct evolution under monotonic and cyclic loading, together with its cumulative changes over successive cycles, highlights its role in transmitting the effects of loading history to the stress response.

Taken together, Figs.~\ref{fig:state-evolution} and \ref{fig:state-associations} reveal complementary roles of the learned internal variables in representing initial material conditions, accommodating recoverable and cumulative changes during loading, and governing the subsequent stress response. Rather than prescribing individual variables to represent specific structural quantities, GraCoLE identifies a compact internal state whose coordinates collectively describe the material memory relevant to constitutive prediction.

\subsection{Finite-element implementation and validation}
\label{sec:finite-element-validation}

In geotechnical analysis, a constitutive model links the local response of soil to stress redistribution and deformation across a domain. To assess whether GraCoLE can make this transition from material-point predictions to boundary-value analysis, we implemented the calibrated model in a finite-element formulation that couples the internal-state evolution examined above to the equilibrium equations. To test whether the implementation reproduces measured specimen responses under controlled boundary conditions, we first simulated homogeneous deformation in laboratory tests. To assess how spatially varying strain histories affect the overall response and the distribution of deformation, we then performed nonuniform simulations. The SANISAND model of \citet{DafaliasManzari2004} provides a constitutive benchmark for both sets of simulations.

\subsubsection{Homogeneous-field modelling}
\label{sec:fe-homogeneous}

The homogeneous-field simulations assess whether the finite-element implementation of GraCoLE reproduces the measured specimen response under prescribed laboratory loading conditions. Four tests were selected from the Karlsruhe fine sand database \citep{WichtmannTriantafyllidis2016a,WichtmannTriantafyllidis2016b}, comprising monotonic and cyclic loading under drained conditions (TMD17 and TMCD5, respectively) and under undrained conditions (TMU-AP2 and TCUE20, respectively). The measured axial displacement history was prescribed in each simulation, with the full loading record used for TCUE20.

Under drained conditions, the radial strain was determined from equilibrium at the prescribed lateral effective stress. Under undrained conditions, it was determined by imposing zero volumetric strain. The two conditions are
\begin{subequations}
\label{eq:fe-homogeneous-conditions}
\begin{align}
p-\frac{q}{3} &= \sigma'_{r,0},
\label{eq:fe-homogeneous-drained}\\
\varepsilon_v &= \varepsilon_a+2\varepsilon_r=0,
\label{eq:fe-homogeneous-undrained}
\end{align}
\end{subequations}
where $\sigma'_{r,0}$ is the initial lateral effective stress, which is held constant throughout the drained test, and $\varepsilon_a$ and $\varepsilon_r$ are the axial and radial logarithmic strains, respectively.

The boundary conditions determine the strain increment used to update the constitutive response at each integration point. For GraCoLE, the initial internal state is obtained from $e_0$ and $p_0$ using Eq.~\eqref{eq:initial-state-map}. At each trial strain, the evolution law in Eq.~\eqref{eq:strain-driven-evolution} is integrated from the last converged state by a fourth-order Runge--Kutta scheme, and the effective stresses are evaluated from the free-energy derivatives in Eq.~\eqref{eq:stage1-stress-dissipation}. The updated internal state is carried forward after convergence.

In the drained simulations, the radial strain is an unknown determined by lateral equilibrium. To regularise this calculation, a transverse energy term is added to the calibrated free energy to provide positive radial stiffness at fixed axial strain:
\begin{equation}
\psi_{\mathrm{tr}}
=
\frac{1}{2}H_r
\bigl[\varepsilon_r-\varepsilon_{r,\mathrm{ref}}(\varepsilon_a)\bigr]^2,
\label{eq:fe-transverse-energy}
\end{equation}
where $H_r$ is the transverse stiffness and $\varepsilon_{r,\mathrm{ref}}(\varepsilon_a)$ is the measured radial strain interpolated along the drained KFS reference test TMD15 \citep{WichtmannTriantafyllidis2016a}. The derivatives of $\widehat{\psi}+\psi_{\mathrm{tr}}$ enter the stress calculation used to enforce lateral equilibrium.

The SANISAND benchmark follows the critical-state elastoplastic formulation of \citet{DafaliasManzari2004}. The stress increment is determined by the elastic part of the strain increment, and yielding is governed by a surface centred on the back-stress ratio tensor $\boldsymbol{\alpha}$:
\begin{subequations}
\label{eq:fe-sanisand}
\begin{align}
\mathrm{d}\boldsymbol{\sigma}'
&=\mathbb{C}^{e}:
\bigl(\mathrm{d}\boldsymbol{\varepsilon}
-\mathrm{d}\boldsymbol{\varepsilon}^{p}\bigr),\\
f&=\lVert\mathbf{s}-p\boldsymbol{\alpha}\rVert
-\sqrt{\frac{2}{3}}\,mp=0,
\end{align}
\end{subequations}
where $\mathbb{C}^{e}$ is the elastic stiffness tensor, $\mathbf{s}$ is the deviatoric effective stress tensor and $m$ controls the opening of the yield surface. The plastic flow rule includes a fabric-dependent dilatancy term that governs the volumetric response following load reversal. The stress and internal variables are integrated using adaptive substepping. For the homogeneous benchmark, the constitutive equations were integrated at a material point along the measured axial strain history, using the measured lateral effective stress history for the drained cases and imposing constant volume for the undrained cases. In the nonuniform simulations, the same constitutive update was applied at each integration point. Table~\ref{tab:fe-settings} gives the finite-element settings and the SANISAND parameters used in both sets of simulations.

\begin{table}[htbp]
    \centering
    \caption{GraCoLE and SANISAND parameters.}
    \label{tab:fe-settings}
    \small
    \begin{tabular*}{\textwidth}{@{\extracolsep{\fill}}lclc@{}}
        \hline
        Parameter & Value & Parameter & Value \\
        \hline
        \multicolumn{4}{@{}l}{\textit{GraCoLE}} \\
        $H_r$ (MPa) & 20 & $K_{r\theta},G_{rz}$ (MPa) & $20,20$ \\
        \hline
        \multicolumn{4}{@{}l}{\textit{SANISAND}} \\
        $p_a,\lambda_c,\xi$ & $100\,\mathrm{kPa},\,0.03,\,0.70$ & $e_{\mathrm{c0}},M_c,M_e$ & $1.00,\,1.44,\,0.97$ \\
        $G_0,\nu$ & $98.85,\,0.05$ & $m,h_0,c_h,n_b$ & $0.01,\,8.59,\,0.97,\,0.78$ \\
        $A_0,n_d$ & $0.45,\,3.02$ & $z_{\max},c_z$ & $4,\,600$ \\
        \hline
    \end{tabular*}
\end{table}

\begin{figure}[th]
    \centering
    \includegraphics[width=\linewidth]{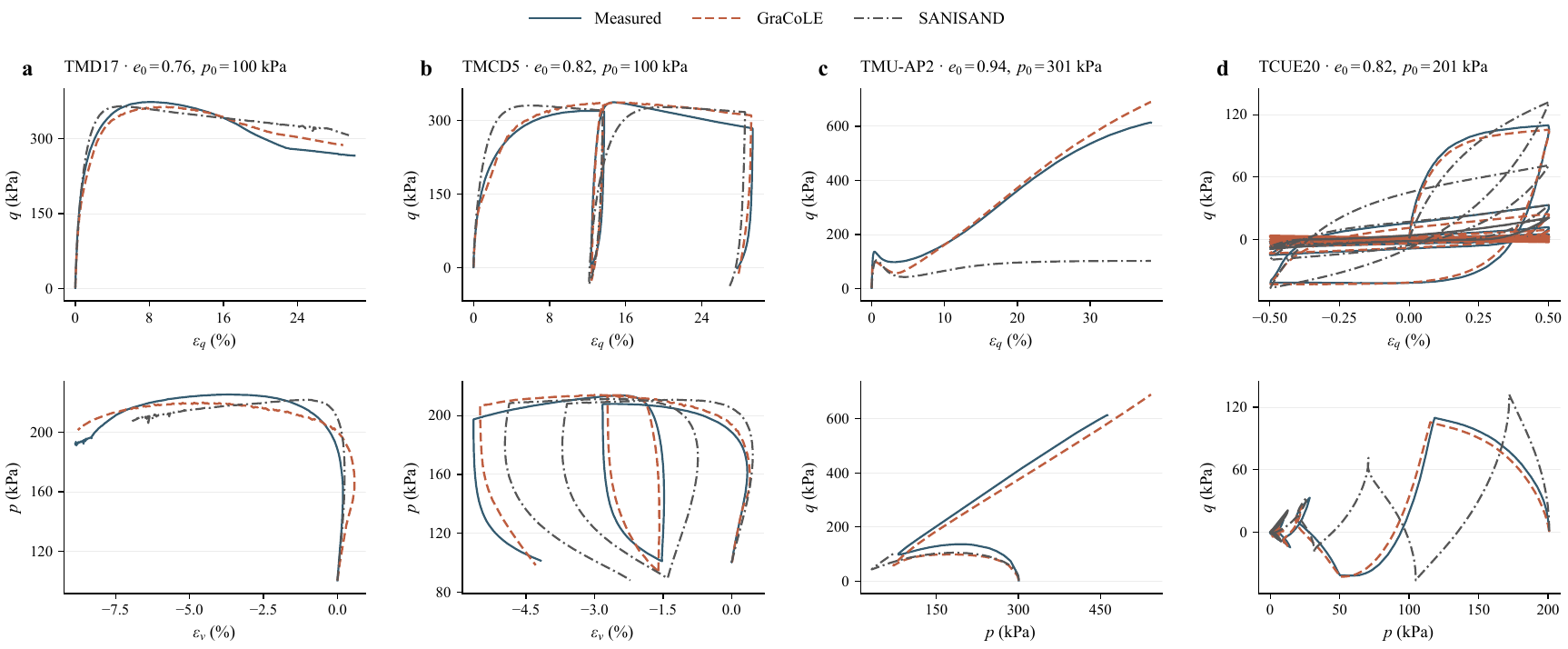}
    \caption{Homogeneous-field responses of GraCoLE and SANISAND compared with KFS measurements.}
    \label{fig:fe-homogeneous}
\end{figure}

Figure~\ref{fig:fe-homogeneous} compares the homogeneous-field responses of GraCoLE and the calibrated SANISAND model with the KFS measurements.

The $q$--$\varepsilon_q$ curves show that GraCoLE accurately captures the peak strength and subsequent softening in TMD17 and follows the measured unloading and reloading branches in TMCD5. For the undrained tests, GraCoLE agrees more closely with the measurements than the calibrated SANISAND model in reproducing the sustained hardening of TMU-AP2 and the shape and stress range of the hysteresis loops in TCUE20.

Under drained conditions, GraCoLE captures the progression of dilation in TMD17 and reproduces the measured positions and volumetric strain ranges of the unloading--reloading loops in TMCD5 more closely than SANISAND. Under undrained conditions, the $p$--$q$ paths show that GraCoLE reproduces the initial decrease and subsequent increase in mean effective stress in TMU-AP2, as well as the evolution towards low mean effective stress during cyclic loading in TCUE20. The agreement in both stress and deformation demonstrates that the calibrated GraCoLE model can reproduce measured specimen responses when loading is applied through finite-element boundary conditions.

\subsubsection{Nonuniform-field modelling}
\label{sec:fe-nonuniform}

The homogeneous-field simulations assessed the ability of GraCoLE to reproduce the measured specimen response when the strain history was uniform throughout the specimen. To evaluate its performance when strain histories vary spatially, we simulated localised surface loading and examined the overall load--settlement response, the stress evolution beneath the loaded area and the distribution of deformation.

\begin{figure}[H]
    \centering
    \includegraphics[width=0.5\linewidth]{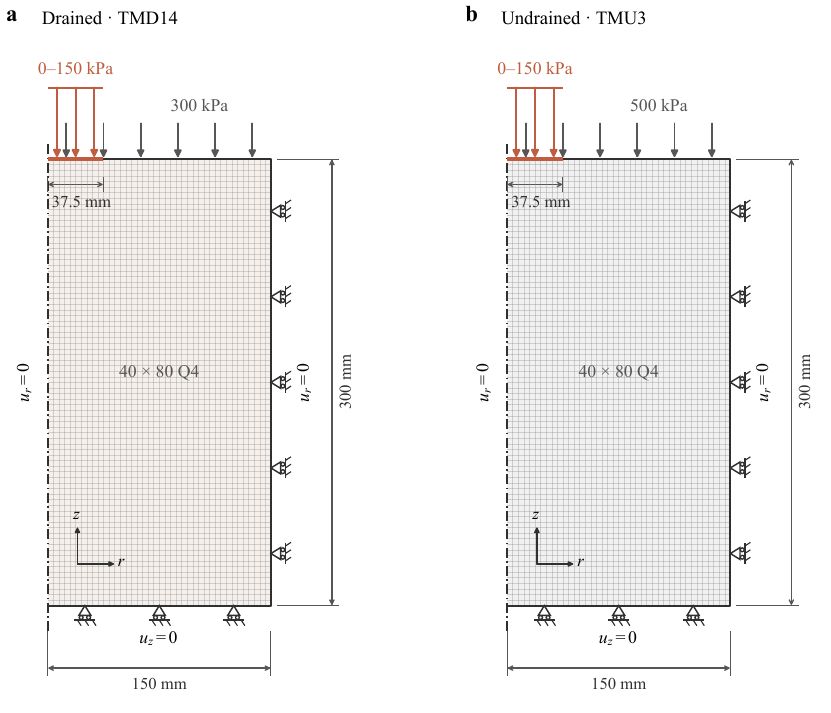}
    \caption{Mesh and boundary conditions for localised surface loading.}
    \label{fig:fe-boundaries}
\end{figure}

The axisymmetric domain shown in Fig.~\ref{fig:fe-boundaries} had a radius of 150~mm and a height of 300~mm and was discretised using $40\times80$ four-node quadrilateral elements in the radial and vertical directions, respectively. The radial displacement was restrained along the symmetry axis and the outer boundary, and the vertical displacement was restrained at the base. A uniform total pressure of 300~kPa in the drained case and 500~kPa in the undrained case was maintained over the top surface. An additional pressure was increased from 0 to 150~kPa over a circular area of radius $R=37.5$~mm centred on the axis.

The initial material states were taken from the drained KFS test TMD14 and the undrained test TMU3, respectively. The drained calculation was performed at zero excess pore pressure, whereas a volumetric penalty was used to enforce the constant-volume condition in the undrained calculation.

The integration-point update follows Section~\ref{sec:fe-homogeneous}, with the axisymmetric logarithmic strain components mapped to the GraCoLE inputs as
\begin{equation}
\varepsilon_v=\varepsilon_{zz}+\varepsilon_{rr}+\varepsilon_{\theta\theta},
\qquad
\varepsilon_q=\varepsilon_{zz}-\frac{\varepsilon_v}{3}.
\label{eq:fe-nonuniform-strain}
\end{equation}
The resulting $p$ and $q$ determine the axial effective stress and the mean of the radial and hoop effective stresses. Under localised loading, the radial and hoop strains can differ and shear can develop in the $rz$ plane. Two elastic terms therefore supply the corresponding normal stress difference and shear stress:
\begin{equation}
\begin{aligned}
\sigma'_{zz} &= p+\frac{2q}{3},
& \frac{\sigma'_{rr}+\sigma'_{\theta\theta}}{2} &= p-\frac{q}{3},\\
\sigma'_{rr}-\sigma'_{\theta\theta}
&= \frac{2K_{r\theta}}{J}
   \bigl(\varepsilon_{rr}-\varepsilon_{\theta\theta}\bigr),
& \sigma'_{rz} &= \frac{G_{rz}}{J}\gamma_{rz},
\end{aligned}
\label{eq:fe-nonuniform-stress}
\end{equation}
where $\gamma_{rz}$ is the engineering shear strain and the two stiffnesses are given in Table~\ref{tab:fe-settings}.

For the undrained GraCoLE update, the volumetric strain input is set to zero. In both models, the finite-element volumetric strain is used to compute the pore pressure $u$ and the total stress as
\begin{equation}
\begin{aligned}
u &= u_0 + K_{\mathrm{vol}}\varepsilon_{v,e}
   + K_{\mathrm{loc}}(\varepsilon_v-\varepsilon_{v,e}),\\
\boldsymbol{\sigma} &= \boldsymbol{\sigma}'+u\mathbf{I},
\end{aligned}
\label{eq:fe-undrained-constraint}
\end{equation}
where $u_0$ is the initial pore pressure and $\varepsilon_{v,e}$ is the mean volumetric strain over the integration points of element $e$. The penalty moduli $K_{\mathrm{vol}}=500$~MPa and $K_{\mathrm{loc}}=50$~MPa control the element mean and the local deviation from it, respectively.

Settlement is expressed as $s/R$, where $s$ is the mean downward displacement of the nodes on the loaded surface and $R$ is the radius of the loaded area. The local stress and strain measures are averaged over the cylindrical region of radius $R$ and depth $2R$ beneath the loaded surface, using reference-volume weights at the integration points.

\begin{figure}[H]
    \centering
    \includegraphics[width=0.8\linewidth]{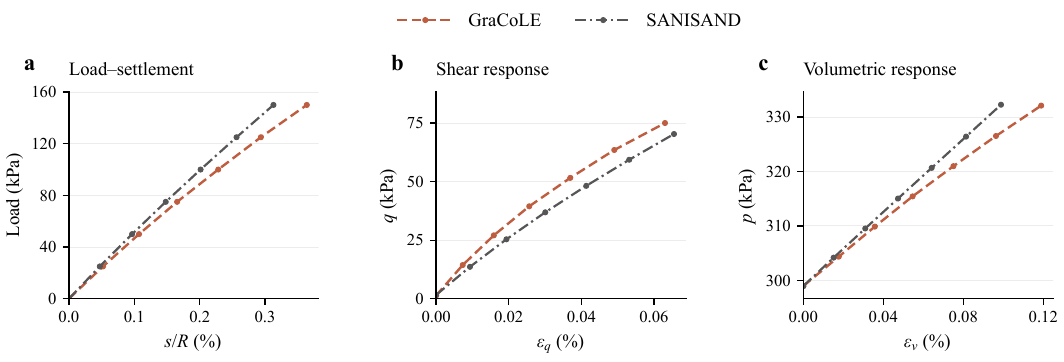}
    \caption{Drained load--settlement and local stress--strain responses.}
    \label{fig:fe-drained-response}
\end{figure}

\begin{figure}[H]
    \centering
    \includegraphics[width=0.8\linewidth]{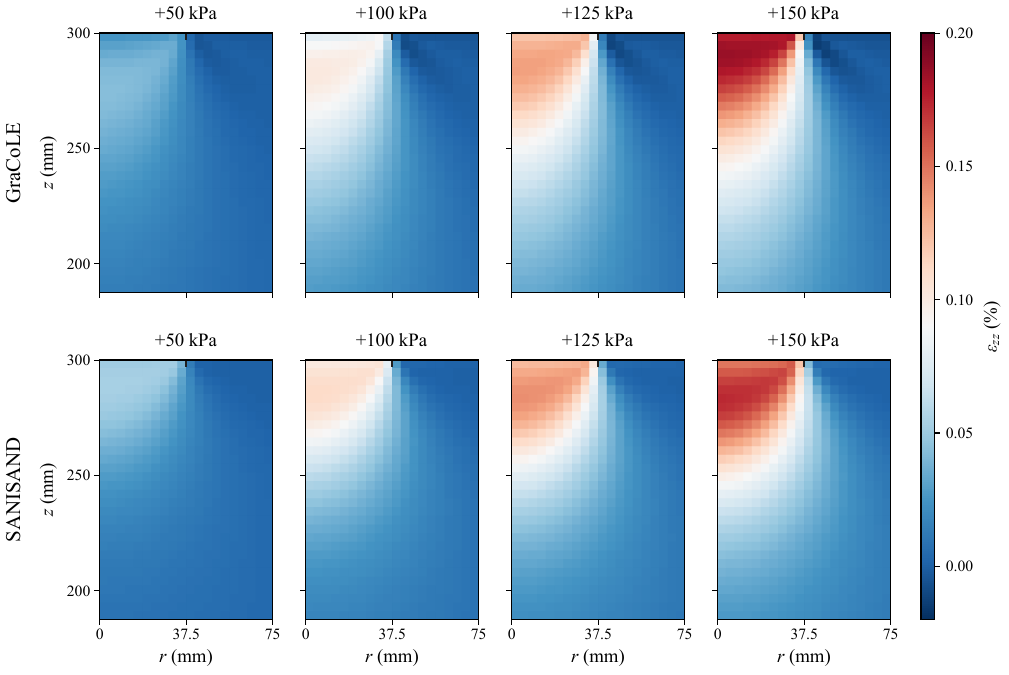}
    \caption{Drained axial strain fields at four load levels.}
    \label{fig:fe-drained-fields}
\end{figure}

Under drained conditions, GraCoLE and SANISAND predict a similar increase in settlement as the applied pressure rises (Fig.~\ref{fig:fe-drained-response}(a)). Beneath the loaded area, both models show increasing deviatoric stress with shear strain and increasing mean effective stress with volumetric compression (Fig.~\ref{fig:fe-drained-response}(b,c)). The axial strain fields show how this deformation is distributed within the soil. In both simulations, axial compression intensifies directly beneath the load and extends to greater depth as the surface settles (Fig.~\ref{fig:fe-drained-fields}). The load--settlement curves thus reflect the progressive development of a compression zone beneath the loaded area.

\begin{figure}[H]
    \centering
    \includegraphics[width=0.8\linewidth]{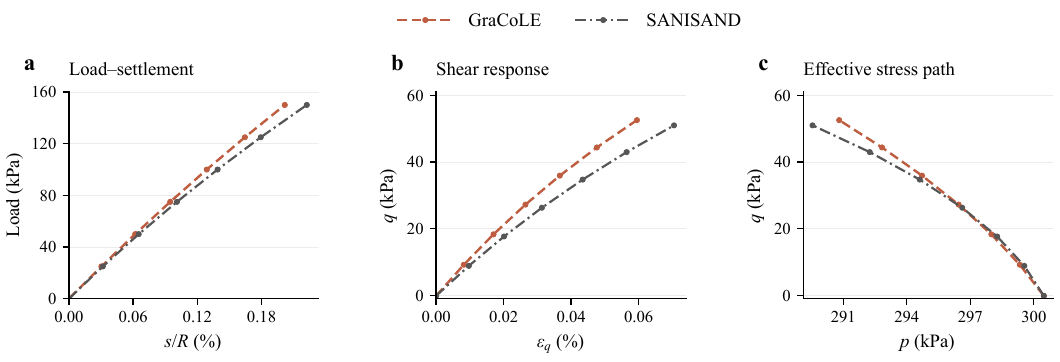}
    \caption{Undrained load--settlement and local responses.}
    \label{fig:fe-undrained-response}
\end{figure}

\begin{figure}[H]
    \centering
    \includegraphics[width=0.8\linewidth]{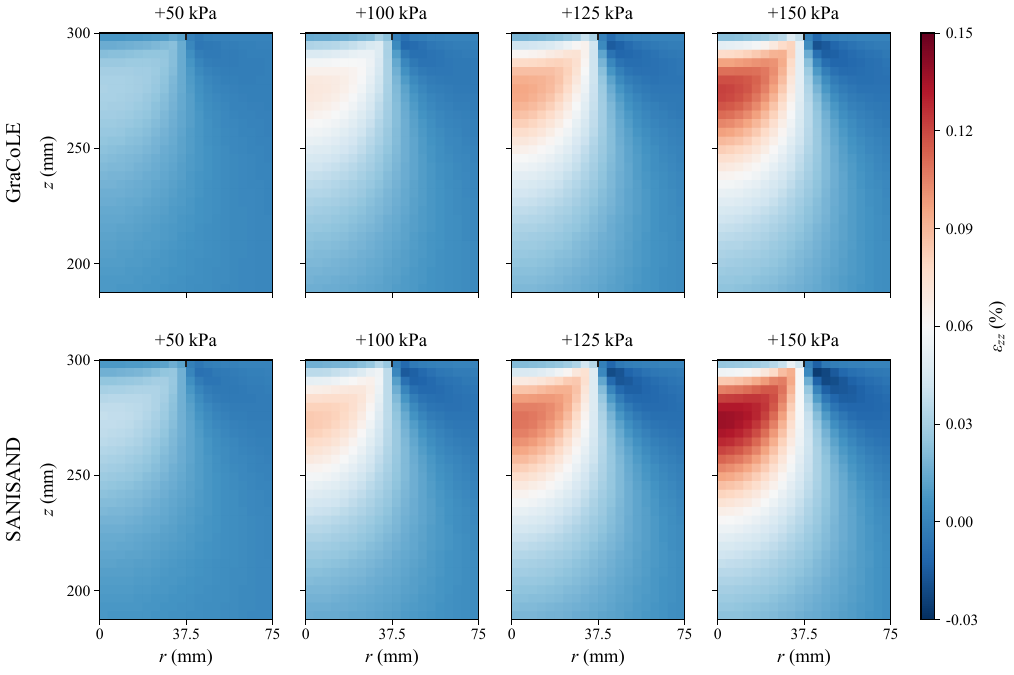}
    \caption{Undrained axial strain fields at four load levels.}
    \label{fig:fe-undrained-fields}
\end{figure}

Under undrained conditions, the two models give comparable load--settlement and local shear responses (Fig.~\ref{fig:fe-undrained-response}(a,b)). Both predict an increase in deviatoric stress accompanied by a decrease in mean effective stress beneath the loaded area, giving similar effective stress paths (Fig.~\ref{fig:fe-undrained-response}(c)). As settlement increases, both models predict a growing zone of axial compression with its maximum below the loaded surface (Fig.~\ref{fig:fe-undrained-fields}). Under the near-constant-volume constraint, this axial compression is accommodated by transverse extension, linking the surface settlement to changes in the shape of the soil beneath the load.

The homogeneous-field simulations show that GraCoLE reproduces measured specimen responses under monotonic and cyclic loading when the loading is imposed through finite-element boundary conditions (Fig.~\ref{fig:fe-homogeneous}). The nonuniform-field simulations extend this assessment to spatially varying strain histories. Equilibrium couples the same constitutive update across the domain, and the resulting relation between surface settlement and the development of local deformation is consistent with that obtained using SANISAND. Together, these results demonstrate the effectiveness of GraCoLE as a constitutive modelling framework for finite-element analysis, reproducing measured specimen responses and capturing how the development of local deformation gives rise to the overall response under nonuniform loading.

\section{Conclusions}
\label{sec:conclusions}

This study establishes a cross-scale constitutive modelling framework, GraCoLE, in which internal variables provide the link between evolving particle contact networks and the macroscopic mechanical response of granular materials. Rather than prescribing structural descriptors in advance, GraCoLE combines graph-based representation learning with thermodynamic constraints to jointly discover internal variables, their evolution laws and explicit free-energy functions. The results demonstrate that the complex structural evolution of granular assemblies can be represented by a six-dimensional internal state for the loading programmes investigated. The symbolic formulation transforms this learned representation into explicit and differentiable constitutive relations, with exact recovery of the initial stresses embedded in the free-energy expression. A key advance lies in separating constitutive discovery from material calibration: particle-scale information provides the basis for identifying the constitutive structure, while macroscopic measurements determine its material-specific parameters and initial-state mapping. This separation enables knowledge of particle-scale evolution to inform constitutive prediction even when only macroscopic measurements are available.

The identified internal variables provide a compact representation of material memory through their collective dependence on initial conditions, loading history and coupling with the stress response. Their mechanical significance extends beyond their associations with measurable initial conditions, as different state coordinates contribute differently to the evolution of mean and deviatoric stresses. The combination of directional and arc-length contributions enables a unified, rate-independent description of recoverable state changes and progressive structural evolution without requiring an explicit elastic--plastic strain decomposition. With appropriate extensions to the stress representation, the finite-element implementation further demonstrates that the contact-informed constitutive relations can reproduce measured specimen responses and capture the interaction between local deformation and global equilibrium under spatially nonuniform loading. The agreement with experimental measurements and the comparable boundary-value responses obtained using SANISAND establish the potential of the learned internal-state description as a constitutive basis for geotechnical analysis.

The central contribution of this study is a new paradigm for AI-driven constitutive modelling of granular materials, in which the internal-state representation and its governing constitutive relations become joint objects of discovery. This extends the role of artificial intelligence from learning macroscopic mechanical responses to uncovering the constitutive descriptions underlying them. The present framework relies on DEM-generated contact information, and incorporating particle-scale experimental observations would further strengthen the physical basis of the identified internal variables. Extending the separately identified drained and undrained models to a unified three-dimensional formulation under general loading conditions represents another important direction for future research. Ultimately, GraCoLE lays the foundation for a new generation of constitutive models in which the evolving microstructure of materials provides a systematic basis for the discovery of continuum constitutive laws and the prediction of engineering-scale behaviour.

\section*{CRediT authorship contribution statement}
Yi Zhu: Methodology, Software, Visualization, Writing – original draft.
Su Chen: Conceptualization, Funding acquisition, Resources, Writing – review \& editing.
Xiaojun Li: Project administration, Resources, Supervision, Writing – review \& editing.

\section*{Declaration of competing interest}
The authors have no conflicts of interest to declare that are relevant to the content of this article.

\section*{Data and code availability}
All source data and code used in this study to reproduce the results are available on GitHub at \url{https://github.com/AI4Slab01/GraCoLE}.

\section*{Acknowledgements}
This work is under the support of National Natural Science Foundation of China (Grant Numbers U2539204 and 52192675).

\bibliographystyle{elsarticle-harv}
\bibliography{references}

\end{document}